%% file: main.tex
\documentclass{article}
\usepackage{iclr2027_conference,times}

\usepackage[T1]{fontenc}
\usepackage[utf8]{inputenc}

\input{math_commands.tex}

\usepackage{float}
\usepackage{capt-of}
\usepackage{hyperref}
\usepackage{url}
\usepackage{booktabs}
\usepackage{colortbl}
\usepackage{multirow}
\usepackage{tabularx}
\usepackage{graphicx}
\usepackage{listings}
\usepackage[most]{tcolorbox}
\definecolor{datasetband}{RGB}{232,245,233}
\definecolor{promptheader}{RGB}{68,74,82}
\definecolor{promptbody}{RGB}{249,249,250}
\definecolor{algline}{RGB}{105,105,105}
\lstdefinestyle{lgmprompttext}{
  basicstyle=\linespread{1}\rmfamily\fontsize{9pt}{11.8pt}\selectfont,
  moredelim=**[is][\ttfamily]{@@MONO@@}{@@ENDMONO@@},
  moredelim=**[s][\ttfamily]{<}{>},
  morekeywords={SYSTEM,USER},
  keywordstyle=\bfseries,
  columns=fullflexible,
  keepspaces=true,
  breaklines=true,
  breakatwhitespace=true,
  breakindent=0.8em,
  showstringspaces=false,
  upquote=true,
  xleftmargin=0pt,
  xrightmargin=0pt
}
\newcounter{lgmalgorithm}
\newenvironment{lgmalgorithm}[2]{%
  \refstepcounter{lgmalgorithm}\label{#2}%
  \begin{figure}[H]
  \centering
  \begin{minipage}{0.98\textwidth}
  \small
  \hrule height 0.7pt
  \vspace{3pt}
  \noindent\textbf{Algorithm \thelgmalgorithm}\quad #1
  \vspace{3pt}
  \hrule height 0.35pt
  \vspace{3pt}
}{%
  \vspace{2pt}
  \hrule height 0.7pt
  \end{minipage}
  \end{figure}
}
\newcommand{\algindent}{\hspace*{1.15em}}
\newcommand{\algline}[2]{\textcolor{algline}{#1} & #2 \\}
\newcounter{lgmprompt}
\newtcblisting{lgmpromptbox}[2][]{%
  enhanced,
  breakable,
  listing only,
  colback=promptbody,
  colframe=promptheader,
  colbacktitle=promptheader,
  coltitle=white,
  fonttitle=\bfseries\small,
  title={#2},
  title after break={#2\space(continued)},
  boxrule=0.35pt,
  arc=1.2mm,
  outer arc=1.2mm,
  left=3.5mm,
  right=3.5mm,
  top=2.5mm,
  bottom=2.5mm,
  lines before break=8,
  before skip=5pt,
  after skip=7pt,
  listing options={style=lgmprompttext},
  #1
}

\title{\raggedright LGMem: Lightweight Graph Memory for Long-Term Conversational Agents}

\author{%
  Zhipeng Zhang$^{1}$,\enspace Haoran Xiong$^{1}$,\enspace Yang Yang$^{1}$,\enspace Junbo Wang$^{2}$,\enspace Yipeng Yu$^{3}$,\\
  \textbf{Guoqing Chao}$^{4}$,\enspace \textbf{Liang Yao}$^{1}$\thanks{Corresponding Author.}\\
  \begin{tabular}[t]{@{}l@{\qquad}l@{}}
    $^{1}$\,Sun Yat-sen University & $^{2}$\,Northwestern Polytechnical University\\
    $^{3}$\,Taobao \& Tmall Group, Alibaba & $^{4}$\,Harbin Institute of Technology
  \end{tabular}\\
  {\hypersetup{hidelinks,pdfhighlight=/N}\normalfont\normalsize\ttfamily \href{mailto:zhangzhp56@mail2.sysu.edu.cn}{zhangzhp56@mail2.sysu.edu.cn}; \href{mailto:yaoliang3@mail.sysu.edu.cn}{yaoliang3@mail.sysu.edu.cn}}
}

\iclrfinalcopy
\AddToHook{cmd/maketitle/after}{\lhead{Accepted at ICLR 2027}}
\begin{document}

\maketitle

\begin{abstract}
Agents engaged in sustained interactions need to accurately recover dispersed and evolving facts from growing dialogue histories. Existing structured memory systems face two challenges: (1) how to construct memory cost-effectively while preserving fine-grained evidence; and (2) how to reliably obtain sufficient evidence from memory. To address these challenges, we introduce \textbf{L}ightweight \textbf{G}raph \textbf{Mem}ory (LGMem), a memory framework that combines efficient memory construction with reflection-guided iterative retrieval. During construction, LGMem uses lightweight entity and keyword extraction to incrementally connect original sentences through shared anchors, building graph memory that retains raw dialogue evidence without calls to large language models (LLMs). At query time, LGMem uses local graph propagation to retrieve candidate evidence across sessions and stateful reflection to identify evidence gaps and iteratively refine queries to gather missing evidence. Experiments across multiple benchmarks show consistent QA gains over strong baselines. With GPT-5.6-Luna, LGMem improves QA accuracy on LongMemEval-S by 2.5\% relative to the strongest baseline while reducing generative token consumption for memory construction and access by 97.95\%. On BEAM, LGMem significantly outperforms the strongest baselines across dialogue histories ranging from 100K to 1M tokens, achieving relative QA score improvements of 8.4\%--13.3\% and token reductions of 28.2\%--84.5\%, demonstrating a favorable trade-off between QA performance and token cost.
\end{abstract}

\section{Introduction}

As interactions continue over time, agents need to remember user facts and preferences across sessions, track information updates, and combine dispersed clues to answer current questions~\citep{zhang2025memorysurvey,wu2025longmemeval}. Long-term memory must support not only the storage of interaction histories but also continuous updates and question-driven access~\citep{du2025rethinkingmemory}. As dialogue histories grow, evidence becomes dispersed across sessions and speakers, while information updates and conflicting records complicate cross-session question answering~\citep{maharana2024evaluating,wu2025longmemeval,tavakoli2026beam}. Feeding the entire history into a long-context model increases processing costs as the history grows, while a larger context window does not ensure reliable use of distant evidence~\citep{liu2024lostmiddle}. Consequently, long-term dialogue QA requires efficient retrieval and integration of question-relevant evidence from accumulated histories.

Existing agent memory methods manage growing interaction histories through compression, consolidation, and structured indexing. Summaries and compact states reduce the amount of information processed during subsequent access~\citep{liu2026simplemem,zhou2026mem1}. LightMem~\citep{fang2026lightmem}, for example, combines lightweight filtering with topic-grouped summarization and schedules long-term memory consolidation offline to reduce online processing costs. Multi-granularity indexes and graphs connect dispersed information to support retrieval across segments~\citep{jiang2026magma,zhuang2026linearrag}. MemGAS~\citep{xu2026memgas} associates memories at multiple granularities and adaptively selects the retrieval granularity for each query. During memory access, MRAgent~\citep{ji2026mragent} and REMem~\citep{shu2026remem} collect answer evidence through iterative graph exploration and retrieval.

However, existing structured memory systems still face two challenges in memory construction and access. First, fact extraction, summarization, and memory consolidation based on large language models (LLMs) repeatedly process incoming information and revisit existing memory, accumulating model calls, token consumption, and processing time~\citep{fang2026lightmem,chhikara2025mem0}. Because future queries are unknown during construction, compressing raw dialogue risks discarding details needed for later answers. Even a summary that accurately captures the main content can omit specific dates or conditions required by a query. Second, initial retrieval does not guarantee sufficient evidence for cross-session questions, especially when relevant facts and temporal relations are distributed across multiple sessions. To answer such questions, a memory system must assess the accumulated evidence, identify missing information, and guide subsequent retrieval accordingly.

\begingroup
\setlength{\intextsep}{8pt}
\setlength{\textfloatsep}{10pt}
\begin{figure}[t]
  \centering
  \includegraphics[width=0.95\textwidth]{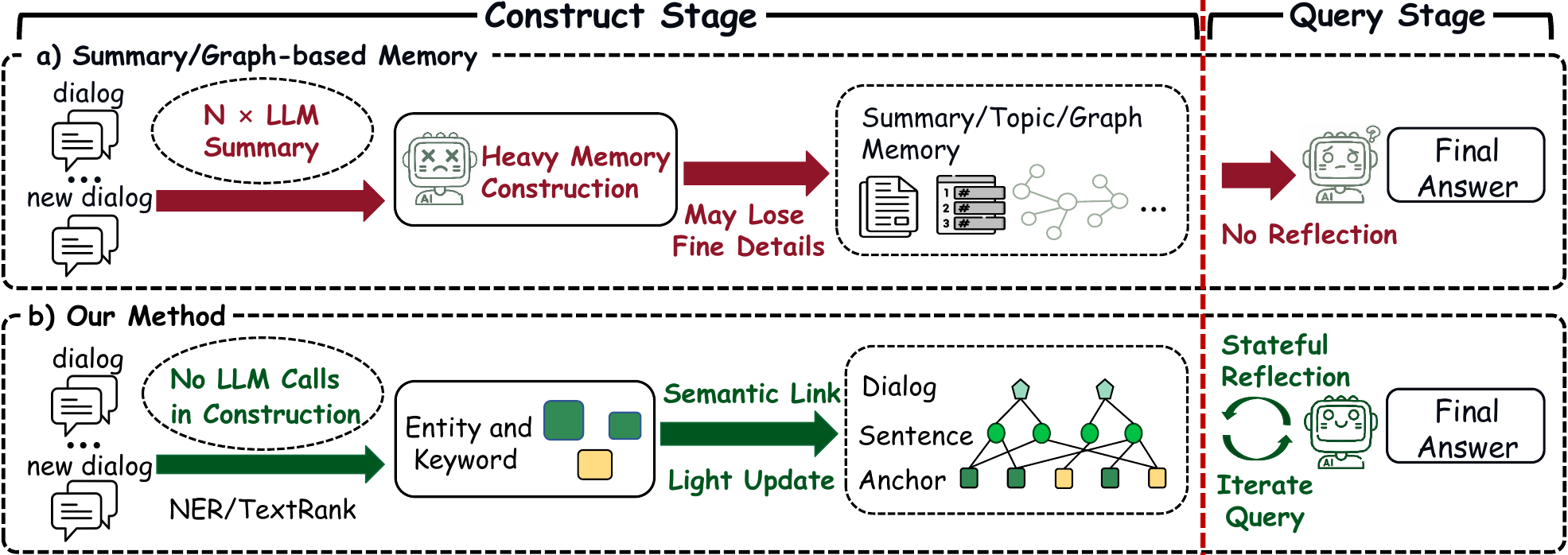}
  \caption{Comparison of existing memory methods and LGMem.}
  \label{fig:lgm-motivation}
\end{figure}
\endgroup

We therefore introduce \textbf{L}ightweight \textbf{G}raph \textbf{Mem}ory (LGMem), a new memory framework that combines efficient, evidence-preserving construction with reflection-guided iterative retrieval. As shown in Figure~\ref{fig:lgm-motivation}, LGMem retains and organizes raw evidence during history ingestion and defers question-specific evidence selection and integration to query time. During construction, LGMem connects original sentences through shared entity and keyword anchors. It incrementally builds graph memory with sentence--segment membership links, preserving raw dialogue evidence, provenance, and temporal information without LLM calls. At query time, LGMem first retrieves candidate evidence across sessions through anchor activation and local graph propagation. It then uses stateful reflection to assess the evidence, track known information and remaining gaps in an explicit query state, and refine queries to iteratively gather missing evidence.

On LongMemEval-S with GPT-5.6-Luna, LGMem improves QA accuracy over the strongest baseline, REMem-I, by 2.54\%, while reducing generative token consumption for memory construction and access by 97.95\%. On BEAM, LGMem significantly outperforms the strongest baselines, MemGAS at 100K, REMem-I at 500K, and MRAgent at 1M, by 9.84\%, 8.39\%, and 13.33\%, respectively, with corresponding token reductions of 84.49\%, 72.57\%, and 28.20\%.
\textbf{The code is available at}~\url{https://github.com/zhangzhp56/LGMem}.
Our main contributions are as follows:
\begin{itemize}
    \item We introduce LGMem, a lightweight graph memory framework that incrementally organizes raw dialogue evidence into a unified anchor--sentence--segment graph. By using entity and keyword anchors, LGMem preserves fine-grained evidence and provenance without relying on LLMs during memory construction.
    \item We further introduce stateful reflection into LGMem's iterative memory access. By maintaining an explicit query state, LGMem assesses accumulated evidence, identifies unresolved gaps, and guides follow-up retrieval through lightweight local graph propagation.
    \item Extensive experiments on LongMemEval-S with two generator backbones and on BEAM with dialogue histories up to 1M tokens show that LGMem consistently improves QA performance while substantially reducing generative token consumption, demonstrating a favorable quality--efficiency trade-off.
\end{itemize}

\section{Method}
\label{sec:method}

\subsection{Overview}
\label{sec:method-overview}

\paragraph{Problem setting.}
We study long-term dialogue QA over sequentially arriving sessions $\mathcal{D}_t$, each with a timestamp $\tau_t$ and speaker information. Given a question $q$ and an optional reference time $\tau_q$, the system produces an answer $\hat y$ grounded in the dialogue history. Answering may require integrating facts across sessions and reasoning about temporal relations and information updates.

\begin{figure}[t]
  \centering
  \includegraphics[width=\textwidth]{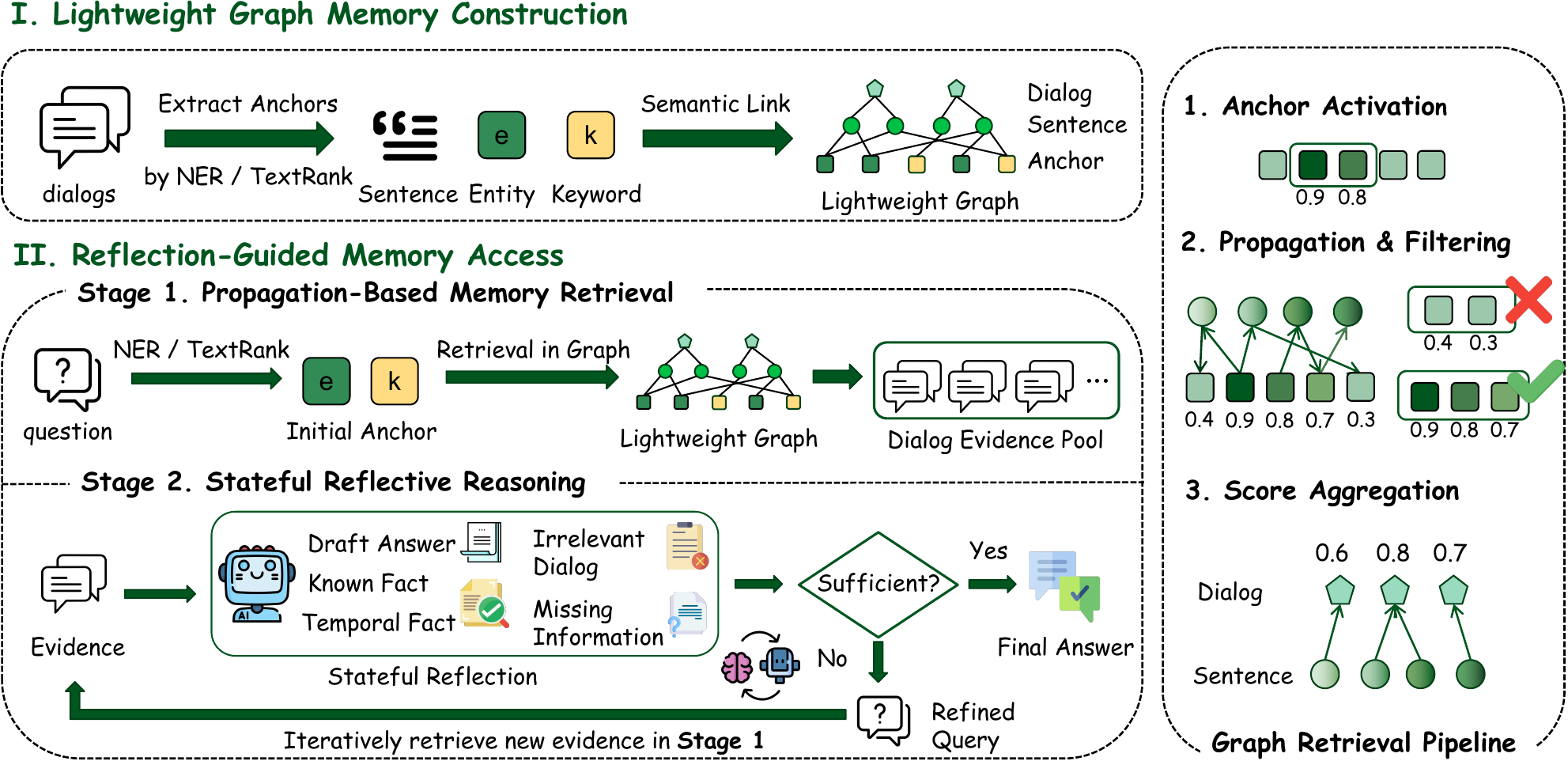}
  \caption{\textbf{Overview of LGMem.}
  \textbf{I. Lightweight Graph Memory Construction.}
  LGMem uses entity and keyword anchors to organize original sentences and their parent segments into an incrementally updated relation-free graph without LLM calls.
  \textbf{II. Reflection-Guided Memory Access.}
  LGMem retrieves dialogue evidence through anchor activation and local graph propagation, then uses stateful reflection to assess evidence sufficiency and refine queries to gather missing information before final answer generation.}
  \label{fig:lgm-method}
\end{figure}

\paragraph{Pipeline overview.}
LGMem separates persistent memory construction from query-local iterative access, as illustrated in Figure~\ref{fig:lgm-method}. Each arriving session incrementally updates graph memory $\mathcal{G}_t$, while each question maintains an evidence pool and an explicit query state that guide retrieval until sufficient evidence supports answer generation. Sections~\ref{sec:graph-construction} and~\ref{sec:memory-access} describe the two stages.

\subsection{Lightweight Graph Memory Construction}
\label{sec:graph-construction}

Inspired by LinearRAG~\citep{zhuang2026linearrag}, LGMem represents dialogue history with three node types: segments $d_k$ that preserve contiguous dialogue context, sentences $s_j$ that provide fine-grained evidence, and anchors $a_i$ that represent extracted entities or keyword phrases. These nodes form a unified, relation-free anchor--sentence--segment graph: anchors link to their source sentences, and each sentence links to its unique parent segment.

\paragraph{Evidence units and shared anchors.}
Each arriving session $\mathcal{D}_t$ is segmented into consecutive windows of dialogue turns, and each turn is split into sentences. Segment and sentence nodes retain raw text, session and speaker provenance, and the session timestamp $\tau_t$. LGMem extracts anchors through two complementary lightweight methods: named entity recognition (NER) using spaCy~\citep{honnibal2020spacy} and sentence-level keyphrase extraction using TextRank~\citep{mihalcea2004textrank}. Entity anchors provide object-level links, while keyword anchors capture recurring activities, topics, and concepts. Shared anchors connect dispersed sentences, while sentence--segment membership provides access to the original context.

\paragraph{Incremental ingestion.}
Upon receiving a new session, LGMem appends its segment and sentence nodes and the corresponding links to the existing graph. Extracted entities and keyphrases are matched to existing anchor nodes of the same type, and a new anchor node is created only when no match is found. This incremental process updates the memory to $\mathcal{G}_t$ without LLM calls while retaining raw evidence for later queries.

\subsection{Reflection-Guided Memory Access}
\label{sec:memory-access}

At query time, LGMem alternates propagation-based retrieval with stateful reflection: retrieval gathers candidate evidence, and reflection assesses the accumulated evidence and formulates follow-up queries for unresolved gaps.

\subsubsection{Propagation-Based Memory Retrieval}
\label{sec:propagation-retrieval}

Given a retrieval query, LGMem activates relevant anchors and propagates their scores through neighboring sentences and anchors before aggregating sentence scores to rank their parent segments. Following shared anchors across hops enables retrieval to reach related evidence distributed across sessions beyond the initially activated concepts.

\paragraph{Query activation.}
Given a retrieval query $q'$, which may be the original question or a follow-up query, LGMem extracts entity and keyword anchors. Let $\operatorname{sim}(x,y)$ denote the cosine similarity between text embeddings~\citep{reimers2019sentencebert}, and let $\mathcal{U}_i(q')$ denote the query anchors of the same type as graph anchor $a_i$. Its relevance score is
\begin{equation}
    r_i=\max_{u\in\mathcal{U}_i(q')}\operatorname{sim}(u,a_i).
    \label{eq:anchor-query-score}
\end{equation}
LGMem selects up to $K_a$ anchors with the highest relevance scores as seeds and assigns them initial activations $z_i^{(0)}=r_i$; all remaining anchors have zero initial activation.

\paragraph{Local propagation.}
At hop $\ell$, each anchor whose activation $z_i^{(\ell-1)}$ reaches the propagation threshold $\theta_p$ selects up to $K_p$ unvisited neighboring sentences with the highest similarities to $q'$. The threshold limits further traversal to sufficiently strong signals. Let $\mathcal{A}_j^{(\ell)}$ denote the expanding anchors that select sentence $s_j$ at hop $\ell$. Its score combines its query relevance with the strongest activation among these anchors:
\begin{equation}
    h_j^{(\ell)} =
    \operatorname{sim}(q',s_j)\max_{a_i\in\mathcal{A}_j^{(\ell)}}z_i^{(\ell-1)}.
    \label{eq:sentence-propagation-score}
\end{equation}
Each selected sentence passes its score to its neighboring anchors. Let $\mathcal{C}_i^{(\ell)}$ denote the selected sentences connected to anchor $a_i$. Its activation is updated by retaining the strongest score observed so far:
\begin{equation}
    z_i^{(\ell)} =
    \max\!\left\{z_i^{(\ell-1)},
    \max_{s_j\in\mathcal{C}_i^{(\ell)}}h_j^{(\ell)}\right\}.
    \label{eq:anchor-propagation-update}
\end{equation}
Anchors whose updated activation reaches $\theta_p$ expand at the next hop, allowing retrieval to follow entities or topics discovered in the selected sentences. Propagation stops when no anchors remain for further expansion or when the hop limit $L$ is reached. The final score of sentence $s_j$ is $h_j=\max_{1\leq\ell\leq L}h_j^{(\ell)}$.

\paragraph{Segment ranking and evidence output.}
For each segment $d_k$, the graph evidence score $g(d_k)$ aggregates at most its top $K_g$ supporting-sentence scores with a logarithmic length penalty, limiting the influence of long segments containing many weak matches. After separately normalizing graph evidence scores and dense query--segment similarities, LGMem computes the final segment score:
\begin{equation}
    \operatorname{score}(d_k)=\widetilde{g}(d_k)
    +\lambda_d\widetilde{\operatorname{sim}}(q',d_k)
    +\lambda_r\rho(d_k).
    \label{eq:segment-score}
\end{equation}
The graph term captures associative evidence reached through shared anchors, while dense similarity preserves direct relevance to $q'$. The recency term $\rho(d_k)$ gives a modest preference to later evidence when subsequent conversations update earlier information. The coefficients $\lambda_d$ and $\lambda_r$ control the contributions of dense similarity and dialogue recency. We set $\lambda_d=0.15$ and $\lambda_r=0.05$ in all experiments. LGMem returns the top-ranked segments together with high-scoring supporting sentences: segments preserve the surrounding dialogue context, while supporting sentences highlight the evidence identified through graph propagation. Each item retains a stable identifier and its session, speaker, and temporal provenance for subsequent reflection. Further configuration details are provided in Appendix~\ref{app:key-configurations}.

\subsubsection{Stateful Reflective Reasoning}
\label{sec:stateful-reflection}

\paragraph{Evidence pool and query state.}
Across retrieval rounds, the evidence pool $\mathcal{P}^{(r)}$ stores accumulated raw evidence, while the blocked set $\mathcal{B}^{(r)}$ records evidence excluded from subsequent retrieval. Evidence items are merged by stable identifier and ranked. Let $\mathcal{X}^{(r)}$ denote the resulting evidence view presented to the reflection module at round $r$.

LGMem organizes its current findings in an explicit query state
$\mathcal{S}^{(r)}=(\widetilde y^{(r)},\mathcal{F}^{(r)},\mathcal{T}^{(r)},\mathcal{M}^{(r)})$, consisting of a draft answer, evidence-supported facts, structured temporal records, and unresolved information gaps. Separating the persistent evidence pool from the explicit query state allows LGMem to retain raw evidence while tracking what has been established and what remains unresolved. Both persist across retrieval rounds, and state entries retain references to their supporting evidence.

\paragraph{Reflection and targeted retrieval.}
At round $r$, an LLM-based reflection procedure $\Phi$ takes the original question and its time reference, the current evidence view $\mathcal{X}^{(r)}$, the previous query state $\mathcal{S}^{(r-1)}$, and the query history $\mathcal{H}^{(r)}$, which contains all queries executed through that round. It returns an updated state, follow-up queries $\mathcal{Q}^{(r+1)}$, newly blocked evidence identifiers $\Delta\mathcal{B}^{(r)}$, an evidence-sufficiency judgment $b^{(r)}\in\{0,1\}$, and a confidence score $c^{(r)}\in[0,1]$:
\begin{equation}
    \big(\mathcal{S}^{(r)},\mathcal{Q}^{(r+1)},
    \Delta\mathcal{B}^{(r)},b^{(r)},c^{(r)}\big)
    =\Phi\!\left(q,\tau_q,\mathcal{X}^{(r)},
    \mathcal{S}^{(r-1)},\mathcal{H}^{(r)}\right).
    \label{eq:reflection-update}
\end{equation}
The procedure incorporates newly supported information into the state, uses evidence timestamps and $\tau_q$ to interpret temporal relations, and updates the draft answer and remaining gaps. If the evidence is insufficient, it generates up to $K_q$ follow-up queries that target the unresolved gaps while retaining relevant entity, event, and temporal constraints. This gap-driven update directs subsequent retrieval toward missing information identified from intermediate findings. Retrieved evidence is merged into the pool before the next state update.

To keep reflection focused as evidence accumulates, the controller may filter an oversized evidence view and block items judged irrelevant. Iterative retrieval terminates when the evidence is sufficient, when no follow-up query or new evidence is available, or when the maximum number of rounds $R$ is reached. The complete iterative procedure is provided in Appendix~\ref{app:stateful-access}.

\paragraph{Final evidence and answer generation.}
After retrieval terminates, LGMem selects up to $K_f$ top-ranked retained evidence items and normalizes relative time expressions in the selected evidence using their session timestamps. Let $\mathcal{X}_q$ denote the resulting final evidence context and $\mathcal{S}_q$ the terminal query state. The answer-generation LLM $\operatorname{Gen}(\cdot)$ produces
\begin{equation}
    \hat y=\operatorname{Gen}(q,\tau_q,\mathcal{X}_q,\mathcal{S}_q).
    \label{eq:final-answer}
\end{equation}
The raw dialogue evidence in $\mathcal{X}_q$ grounds the answer, and $\mathcal{S}_q$ provides the query-specific findings accumulated across retrieval rounds.

\section{Experiments}
\label{sec:experiments}

\subsection{Experimental Setup}
\label{sec:experiment-protocol}

\paragraph{Datasets.}
We evaluate on LongMemEval-S~\citep{wu2025longmemeval} (500 questions) and BEAM~\citep{tavakoli2026beam} at three dialogue-history scales: 100K tokens (400 questions), 500K tokens (700 questions), and 1M tokens (700 questions). Dataset and metric details are in Appendix~\ref{app:datasets-metrics}.

\paragraph{Baselines.}
We compare LGMem with nine representative baselines from five categories---raw-text retrieval: Dense RAG~\citep{lewis2020rag}; hierarchical retrieval: RAPTOR~\citep{sarthi2024raptor}; compression-based memory: LightMem~\citep{fang2026lightmem} and SimpleMem~\citep{liu2026simplemem}; graph-based memory and indexing: LinearRAG~\citep{zhuang2026linearrag}, MAGMA~\citep{jiang2026magma}, and MemGAS~\citep{xu2026memgas}; and iterative memory systems: MRAgent~\citep{ji2026mragent} and REMem-I~\citep{shu2026remem}. Detailed baseline configurations are provided in Appendix~\ref{app:baseline-configurations}.

\paragraph{Experimental protocol.}
We use GPT-5.6-Luna for generative stages and MiniLM for encoding, except that MemGAS retains its official Contriever retriever. We also evaluate all methods with Qwen3.6-27B-FP8 in non-thinking mode on LongMemEval-S and BEAM-100K. Following the official protocols, GPT-4o-mini evaluates LongMemEval-S and GPT-4.1-mini evaluates BEAM with dialogue-level macro-averaging; methods within each BEAM scale share an answer prompt. Judge score is primary and token F1 diagnostic. Costs cover generative memory construction and query reasoning, excluding final answer generation and evaluation.

\subsection{Main Results}
\label{sec:main-luna-results}
\label{sec:luna-efficiency}

\begin{table}[!t]
  \centering
  \renewcommand{\tablename}{Table}
  \setlength{\abovecaptionskip}{2pt}
  \caption{LongMemEval-S performance (\%) and generative memory-processing costs with GPT-5.6-Luna and Qwen3.6-27B-FP8. Within each generator, best values are bold and second-best values are underlined; 0 denotes no generative calls in that stage, and -- indicates exclusion from resource comparisons.}
  \label{tab:longmemeval-results}
  \fontsize{8.2pt}{9.8pt}\selectfont
  \setlength{\tabcolsep}{3.6pt}
  \renewcommand{\arraystretch}{1.18}
  \begin{tabularx}{\textwidth}{@{\hspace{4pt}}>{\raggedright\arraybackslash}X
    *{2}{>{\centering\arraybackslash}p{27pt}}
    *{2}{>{\centering\arraybackslash}p{27pt}}
    @{\hspace{4pt}}*{2}{>{\centering\arraybackslash}p{36pt}}
    @{\hspace{4pt}}cc@{\hspace{14pt}}}
    \toprule
    \multirow{2}{*}{\textbf{Method}}
    & \multicolumn{2}{c}{{\fontsize{8pt}{9pt}\selectfont\textbf{Performance (\%) $\uparrow$}}}
    & \multicolumn{2}{c}{\makebox[64pt][c]{{\fontsize{8pt}{9pt}\selectfont\textbf{Build Tokens (M) $\downarrow$}}}}
    & \multicolumn{2}{c}{\makebox[82pt][c]{{\fontsize{8pt}{9pt}\selectfont\textbf{Reasoning Tokens (M) $\downarrow$}}}}
    & \multirow{2}{*}{{\fontsize{8pt}{9pt}\selectfont\textbf{Total (M) $\downarrow$}}}
    & \multirow{2}{*}{\textbf{Calls $\downarrow$}} \\
    \cmidrule(lr){2-3}\cmidrule(lr){4-5}\cmidrule(lr){6-7}
    & \textbf{Judge} & \textbf{F1}
    & \textbf{In} & \textbf{Out} & \textbf{In} & \textbf{Out} & & \\
    \midrule
    \rowcolor{datasetband}\multicolumn{9}{c}{\textit{GPT-5.6-Luna}} \\
    Dense RAG
      & 63.00 & 45.63
      & -- & -- & -- & -- & -- & -- \\
    LinearRAG
      & 57.40 & 40.26
      & -- & -- & -- & -- & -- & -- \\
    RAPTOR
      & 56.60 & 40.77
      & 53.124 & \underline{1.067}
      & \textbf{0} & \textbf{0}
      & 54.191 & \underline{4,174} \\
    MAGMA
      & 62.60 & 43.56
      & 69.055 & 44.046
      & \textbf{0} & \textbf{0}
      & 113.101 & 224,019 \\
    LightMem
      & 74.60 & 20.42
      & \underline{14.020} & 12.342
      & \textbf{0} & \textbf{0}
      & \underline{26.362} & 10,718 \\
    SimpleMem
      & 71.40 & 45.54
      & 61.636 & 17.715
      & 4.324 & 0.724
      & 84.399 & 9,782 \\
    MemGAS
      & 69.60 & 28.52
      & 82.671 & 5.141
      & 4.495 & \underline{0.051}
      & 92.358 & 38,322 \\
    MRAgent
      & 74.00 & \textbf{58.15}
      & 40.272 & 86.917
      & \underline{3.576} & 0.618
      & 131.383 & 49,383 \\
    REMem-I
      & \underline{78.60} & \underline{54.78}
      & 175.603 & 130.341
      & 4.501 & 0.120
      & 310.565 & 49,179 \\
    \textbf{LGMem (Ours)}
      & \textbf{80.60} & 51.97
      & \textbf{0} & \textbf{0}
      & 5.590 & 0.789
      & \textbf{6.379} & \textbf{906} \\
    \addlinespace[2pt]
    \rowcolor{datasetband}\multicolumn{9}{c}{\textit{Qwen3.6-27B-FP8}} \\
    Dense RAG
      & 57.00 & 44.12
      & -- & -- & -- & -- & -- & -- \\
    LinearRAG
      & 50.00 & 39.72
      & -- & -- & -- & -- & -- & -- \\
    RAPTOR
      & 52.80 & 40.67
      & 54.269 & \underline{1.061}
      & \textbf{0} & \textbf{0}
      & 55.329 & \underline{4,161} \\
    MAGMA
      & 50.80 & 40.08
      & 81.163 & 38.294
      & \textbf{0} & \textbf{0}
      & 119.457 & 247,441 \\
    LightMem
      & \underline{74.40} & 8.68
      & \underline{17.089} & 9.341
      & \textbf{0} & \textbf{0}
      & \underline{26.429} & 12,305 \\
    SimpleMem
      & 58.20 & 43.79
      & 66.364 & 12.356
      & \underline{3.801} & 0.393
      & 82.914 & 9,623 \\
    MemGAS
      & 48.80 & 15.87
      & 86.873 & 2.935
      & 4.511 & \underline{0.090}
      & 94.409 & 38,322 \\
    MRAgent
      & 64.80 & 50.39
      & 42.616 & 64.612
      & 12.008 & 0.830
      & 120.067 & 51,644 \\
    REMem-I
      & 71.80 & \underline{54.51}
      & 168.484 & 73.347
      & 4.366 & 0.370
      & 246.567 & 49,070 \\
    \textbf{LGMem (Ours)}
      & \textbf{77.20} & \textbf{60.08}
      & \textbf{0} & \textbf{0}
      & 5.738 & 0.480
      & \textbf{6.218} & \textbf{890} \\
    \bottomrule
  \end{tabularx}
\end{table}

\begin{table}[!t]
  \centering
  \renewcommand{\tablename}{Table}
  \setlength{\abovecaptionskip}{2pt}
  \caption{BEAM performance (\%) and generative memory-processing costs with GPT-5.6-Luna across 100K--1M-token histories. Qwen3.6-27B-FP8 results on BEAM-100K are reported in Appendix~\ref{app:beam100k-qwen}. Within each scale, best values are bold and second-best values are underlined; 0 denotes no generative calls in that stage, and -- indicates exclusion from resource comparisons.}
  \label{tab:beam-results}
  \fontsize{8.5pt}{10.2pt}\selectfont
  \setlength{\tabcolsep}{3.6pt}
  \renewcommand{\arraystretch}{1.15}
  \begin{tabularx}{\textwidth}{@{\hspace{4pt}}>{\raggedright\arraybackslash}X
    *{2}{>{\centering\arraybackslash}p{27pt}}
    *{2}{>{\centering\arraybackslash}p{27pt}}
    @{\hspace{4pt}}*{2}{>{\centering\arraybackslash}p{36pt}}
    @{\hspace{4pt}}cc@{\hspace{14pt}}}
    \toprule
    \multirow{2}{*}{\textbf{Method}}
    & \multicolumn{2}{c}{{\fontsize{8pt}{9pt}\selectfont\textbf{Performance (\%) $\uparrow$}}}
    & \multicolumn{2}{c}{\makebox[64pt][c]{{\fontsize{8pt}{9pt}\selectfont\textbf{Build Tokens (M) $\downarrow$}}}}
    & \multicolumn{2}{c}{\makebox[82pt][c]{{\fontsize{8pt}{9pt}\selectfont\textbf{Reasoning Tokens (M) $\downarrow$}}}}
    & \multirow{2}{*}{{\fontsize{8pt}{9pt}\selectfont\textbf{Total (M) $\downarrow$}}}
    & \multirow{2}{*}{\textbf{Calls $\downarrow$}} \\
    \cmidrule(lr){2-3}\cmidrule(lr){4-5}\cmidrule(lr){6-7}
    & \textbf{Judge} & \textbf{F1}
    & \textbf{In} & \textbf{Out} & \textbf{In} & \textbf{Out} & & \\
    \midrule
    \rowcolor{datasetband}\multicolumn{9}{c}{\textit{BEAM-100K}} \\
    Dense RAG
      & 54.25 & 29.05
      & -- & -- & -- & -- & -- & -- \\
    LinearRAG
      & 56.26 & 29.56
      & -- & -- & -- & -- & -- & -- \\
    RAPTOR
      & 47.07 & 27.67
      & 4.339 & 1.298
      & \textbf{0} & \textbf{0}
      & 5.636 & 5,306 \\
    MAGMA
      & 56.76 & 28.66
      & 2.819 & 1.155
      & \textbf{0} & \textbf{0}
      & \underline{3.974} & 5,094 \\
    LightMem
      & 51.34 & 29.73
      & \underline{0.445} & 0.405
      & \textbf{0} & \textbf{0}
      & \textbf{0.850} & \textbf{368} \\
    MemGAS
      & \underline{61.10} & 29.58
      & 4.636 & \underline{0.035}
      & 36.277 & 0.308
      & 41.256 & \underline{567} \\
    SimpleMem
      & 55.61 & 28.88
      & 3.424 & 1.254
      & \underline{0.430} & 0.329
      & 5.437 & 1,620 \\
    MRAgent
      & 56.51 & 29.20
      & 0.471 & 0.613
      & 4.238 & 0.580
      & 5.901 & 1,736 \\
    REMem-I
      & 58.21 & \underline{30.05}
      & 4.871 & 0.517
      & 3.455 & \underline{0.155}
      & 8.999 & 1,317 \\
    \textbf{LGMem (Ours)}
      & \textbf{67.12} & \textbf{30.26}
      & \textbf{0} & \textbf{0}
      & 5.449 & 0.950
      & 6.399 & 891 \\
    \addlinespace[2pt]
    \rowcolor{datasetband}\multicolumn{9}{c}{\textit{BEAM-500K}} \\
    Dense RAG
      & 52.06 & 27.50
      & -- & -- & -- & -- & -- & -- \\
    LinearRAG
      & 53.07 & 27.78
      & -- & -- & -- & -- & -- & -- \\
    RAPTOR
      & 48.46 & 27.86
      & 25.302 & 5.315
      & \textbf{0} & \textbf{0}
      & 30.617 & 21,033 \\
    MAGMA
      & 54.77 & 28.74
      & 21.511 & 8.189
      & \textbf{0} & \textbf{0}
      & 29.700 & 38,055 \\
    LightMem
      & 54.65 & \textbf{31.48}
      & \underline{2.755} & 2.261
      & \textbf{0} & \textbf{0}
      & \textbf{5.017} & 2,258 \\
    MemGAS
      & 51.19 & 26.75
      & 35.515 & \underline{0.144}
      & 80.856 & 0.342
      & 116.856 & \textbf{1,400} \\
    SimpleMem
      & 56.30 & 28.88
      & 26.330 & 9.524
      & \underline{0.757} & 0.573
      & 37.184 & 5,194 \\
    MRAgent
      & 57.74 & 29.41
      & 2.899 & 3.227
      & 8.352 & 1.462
      & 15.940 & 3,767 \\
    REMem-I
      & \underline{59.81} & \underline{30.21}
      & 36.607 & 2.311
      & 6.113 & \underline{0.286}
      & 45.317 & 2,721 \\
    \textbf{LGMem (Ours)}
      & \textbf{64.82} & 30.04
      & \textbf{0} & \textbf{0}
      & 10.651 & 1.781
      & \underline{12.432} & \underline{1,731} \\
    \addlinespace[2pt]
    \rowcolor{datasetband}\multicolumn{9}{c}{\textit{BEAM-1M}} \\
    Dense RAG
      & 50.87 & 28.93
      & -- & -- & -- & -- & -- & -- \\
    LinearRAG
      & 53.00 & 28.60
      & -- & -- & -- & -- & -- & -- \\
    RAPTOR
      & 47.27 & 28.97
      & 43.085 & 6.230
      & \textbf{0} & \textbf{0}
      & 49.315 & 24,570 \\
    MAGMA
      & 52.34 & 29.49
      & 40.524 & 14.738
      & \textbf{0} & \textbf{0}
      & 55.262 & 69,169 \\
    LightMem
      & 53.90 & \textbf{32.00}
      & 4.245 & 3.300
      & \textbf{0} & \textbf{0}
      & \textbf{7.545} & 3,274 \\
    MemGAS
      & 52.41 & 26.84
      & 64.861 & \underline{0.145}
      & 80.538 & 0.394
      & 145.938 & \textbf{1,372} \\
    SimpleMem
      & 55.64 & 28.62
      & 54.071 & 20.200
      & \underline{0.779} & 0.617
      & 75.667 & 8,369 \\
    MRAgent
      & \underline{57.65} & 30.19
      & \underline{4.078} & 3.996
      & 9.246 & 1.483
      & 18.803 & 4,280 \\
    REMem-I
      & 57.06 & \underline{30.64}
      & 68.433 & 2.257
      & 6.119 & \underline{0.298}
      & 77.107 & 2,698 \\
    \textbf{LGMem (Ours)}
      & \textbf{65.34} & 30.57
      & \textbf{0} & \textbf{0}
      & 11.552 & 1.948
      & \underline{13.500} & \underline{1,874} \\
    \bottomrule
  \end{tabularx}
\end{table}

\paragraph{LongMemEval-S.}
As shown in Table~\ref{tab:longmemeval-results}, with GPT-5.6-Luna, LGMem achieves a Judge score of 80.60, outperforming the strongest baseline, REMem-I, by 2.00 percentage points while reducing total generative token consumption by 97.95\%. With Qwen3.6-27B-FP8, LGMem achieves a Judge score of 77.20, maintaining a 2.80-point advantage over LightMem while reducing token consumption by 76.47\%. Across both settings, LGMem uses the fewest generative tokens among the methods included in the resource comparison. LGMem also exhibits a favorable quality--runtime trade-off under local Qwen serving; detailed results and analysis are provided in Appendix~\ref{app:qwen-runtime}.

\paragraph{BEAM.}
As reported in Table~\ref{tab:beam-results}, LGMem achieves the highest Judge score at all three dialogue-history scales. It surpasses the strongest baseline at each scale---MemGAS at 100K, REMem-I at 500K, and MRAgent at 1M---by 6.01, 5.02, and 7.69 percentage points, respectively. Compared with these strongest baselines, LGMem reduces total generative token consumption by 84.49\%, 72.57\%, and 28.20\% at the three scales, respectively. These Judge-score gains are statistically significant at all three history lengths (Appendix~\ref{app:statistical-uncertainty}). Moreover, as the dialogue history grows tenfold from 100K to 1M tokens, its per-question token consumption increases only from 16.00K to 19.29K, indicating that query-time processing does not grow proportionally with the full dialogue history. LightMem and MRAgent construct their persistent memory entries from user turns only, which comprise 5.4--8.5\% of source-dialogue tokens across the three scales (Appendix~\ref{app:lightmem-input-coverage}); this lowers build costs, but even the higher-scoring of the two remains 7.08--10.61 points below LGMem in Judge score.

\paragraph{Overall analysis.}
Across all evaluated settings, LGMem achieves the highest Judge score while using substantially fewer generative tokens than the strongest QA baseline. Iterative memory systems remain competitive: REMem-I is the strongest baseline on BEAM-500K and on LongMemEval-S with Luna, while MRAgent leads on BEAM-1M. However, both methods use substantially more memory-processing tokens than LGMem on LongMemEval-S. Compression-based and graph-based methods show mixed results: LightMem leads the baselines on LongMemEval-S with Qwen, while MemGAS performs strongly on BEAM-100K but incurs high query-time cost. Dense RAG, LinearRAG, and RAPTOR are less competitive overall. These patterns suggest that neither compression nor structured indexing alone guarantees sufficient evidence for every query.

\subsection{Ablation Study}
\label{sec:ablations}

We evaluate five ablated variants with GPT-5.6-Luna on all 500 LongMemEval-S questions. The comparison assesses graph retrieval, TextRank keyword anchors, iterative reflection, temporal processing, and the joint removal of graph retrieval and reflection. Figure~\ref{fig:lgm-ablation} reports the module ablations, Figure~\ref{fig:reflection-round-ablation} shows the effect of reflection depth, and Table~\ref{tab:reflection-strategies} compares reflection strategies.

\begingroup
\setlength{\intextsep}{8pt}
\begin{figure}[!t]
  \centering
  \noindent\begin{minipage}[t]{0.49\textwidth}
    \vspace{0pt}
    \centering
    \setlength{\parskip}{0pt}
    \setlength{\abovecaptionskip}{2pt}
    \setlength{\belowcaptionskip}{0pt}
    \includegraphics[width=\linewidth]{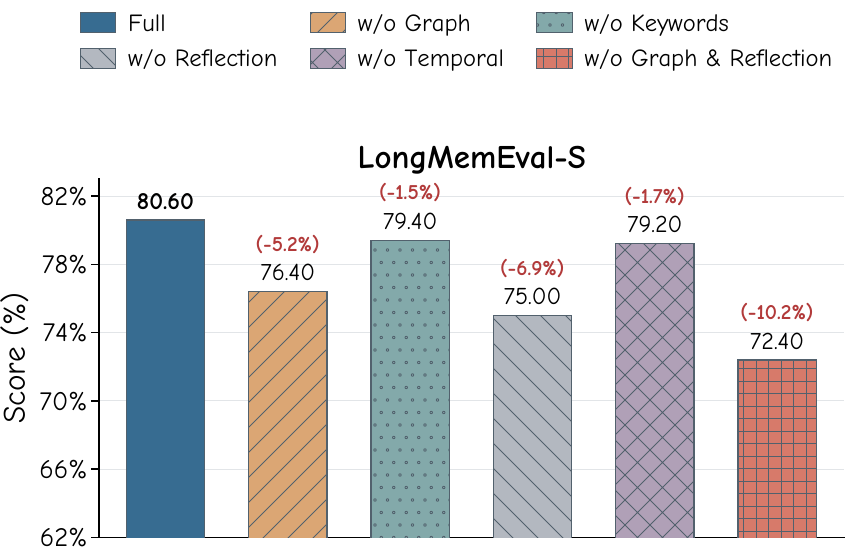}\par
    \nointerlineskip
    \renewcommand{\figurename}{Figure}
    \caption{Module ablations on LongMemEval-S with GPT-5.6-Luna.}
    \label{fig:lgm-ablation}
  \end{minipage}\hfill
  \begin{minipage}[t]{0.49\textwidth}
    \vspace{0pt}
    \centering
    \setlength{\parskip}{0pt}
    \setlength{\abovecaptionskip}{2pt}
    \setlength{\belowcaptionskip}{0pt}
    \includegraphics[width=\linewidth]{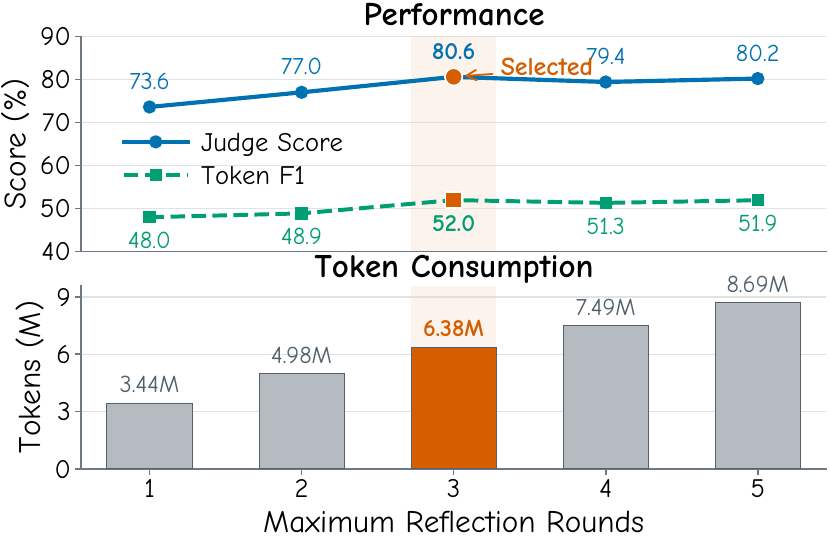}\par
    \nointerlineskip
    \renewcommand{\figurename}{Figure}
    \caption{Score, F1, and tokens by reflection depth on LongMemEval-S.}
    \label{fig:reflection-round-ablation}
  \end{minipage}
\end{figure}
\endgroup

\paragraph{Graph memory and anchors.}
Replacing graph retrieval with dense segment retrieval reduces the score from 80.60\% to 76.40\%, showing the value of structured graph access over direct similarity matching. Removing TextRank keyword anchors lowers the score to 79.40\%, indicating that keyword anchors complement entity anchors. Appendix~\ref{app:graph-retrieval-analysis} further analyzes how anchor selection and propagation depth affect evidence retrieval.

\begin{table}[H]
  \centering
  \renewcommand{\tablename}{Table}
  \caption{Access strategy comparison on LongMemEval-S. All configurations use the same LGMem graph, GPT-5.6-Luna, and final-answer settings. Total tokens include final answer generation.}
  \label{tab:reflection-strategies}
  \fontsize{8.5pt}{10.2pt}\selectfont
  \setlength{\tabcolsep}{3.6pt}
  \renewcommand{\arraystretch}{1.15}
  \begin{tabular*}{0.72\textwidth}{@{\extracolsep{\fill}}lrr@{}}
    \toprule
    \textbf{Access strategy} & \textbf{Judge (\%) $\uparrow$} & \textbf{Total tokens (M) $\downarrow$} \\
    \midrule
    Graph + IRCoT ($k=6$) & 72.80 & 5.459 \\
    Graph + IRCoT ($k=8$) & 75.60 & 6.532 \\
    Graph + IRCoT ($k=12$) & 75.00 & 8.227 \\
    Graph + Self-RAG & 71.00 & 9.341 \\
    LGMem & \textbf{80.60} & 8.599 \\
    \bottomrule
  \end{tabular*}
\end{table}

\paragraph{Query-time access.}
Removing reflection reduces the score from 80.60\% to 75.00\%, indicating that evidence assessment and targeted query refinement are central to query-time access. Removing both graph retrieval and reflection lowers the score further to 72.40\%, showing that structured retrieval and iterative evidence completion both contribute to the full system. Disabling temporal processing yields a score of 79.20\%, indicating that temporal cues also support performance. Further ablations on BEAM-1M also show that removing reflection causes the largest performance drop (Appendix~\ref{app:beam-module-ablations}).

\paragraph{Reflection depth.}
Increasing the maximum reflection rounds from one to three improves the Judge score from 73.60\% to 80.60\% and Token F1 from 47.99\% to 51.97\%, while increasing the tokens consumed during query reasoning from 3.44M to 6.38M (Figure~\ref{fig:reflection-round-ablation}). Further rounds provide no accuracy gain: at four and five rounds, the Judge scores are 79.40\% and 80.20\%, respectively, while the corresponding token consumption rises to 7.49M and 8.69M. The default three-round setting attains the highest Judge score and Token F1, while using fewer tokens than four or five rounds.

\paragraph{Reflection strategy comparison.}
As shown in Table~\ref{tab:reflection-strategies}, we compare our reflection strategy with IRCoT-style and Self-RAG-style alternatives on LongMemEval-S using the same LGMem graph. LGMem achieves a Judge score of 80.60\%, outperforming the best IRCoT-style setting and the Self-RAG-style setting by 5.00 and 9.60 percentage points, respectively. At similar total token use, LGMem also scores 5.60 points higher than IRCoT at $k=12$. These results show that LGMem's reflection strategy is more effective than the alternatives tested on the same graph. LGMem also achieves higher Judge scores than MRAgent and REMem-I in the full-system comparisons (Tables~\ref{tab:longmemeval-results} and~\ref{tab:beam-results}), supporting the effectiveness of the overall method.

\subsection{Case Study}
\label{sec:case-study}

\begin{figure}[!t]
  \centering
  \setlength{\abovecaptionskip}{2pt}
  \includegraphics[width=\linewidth]{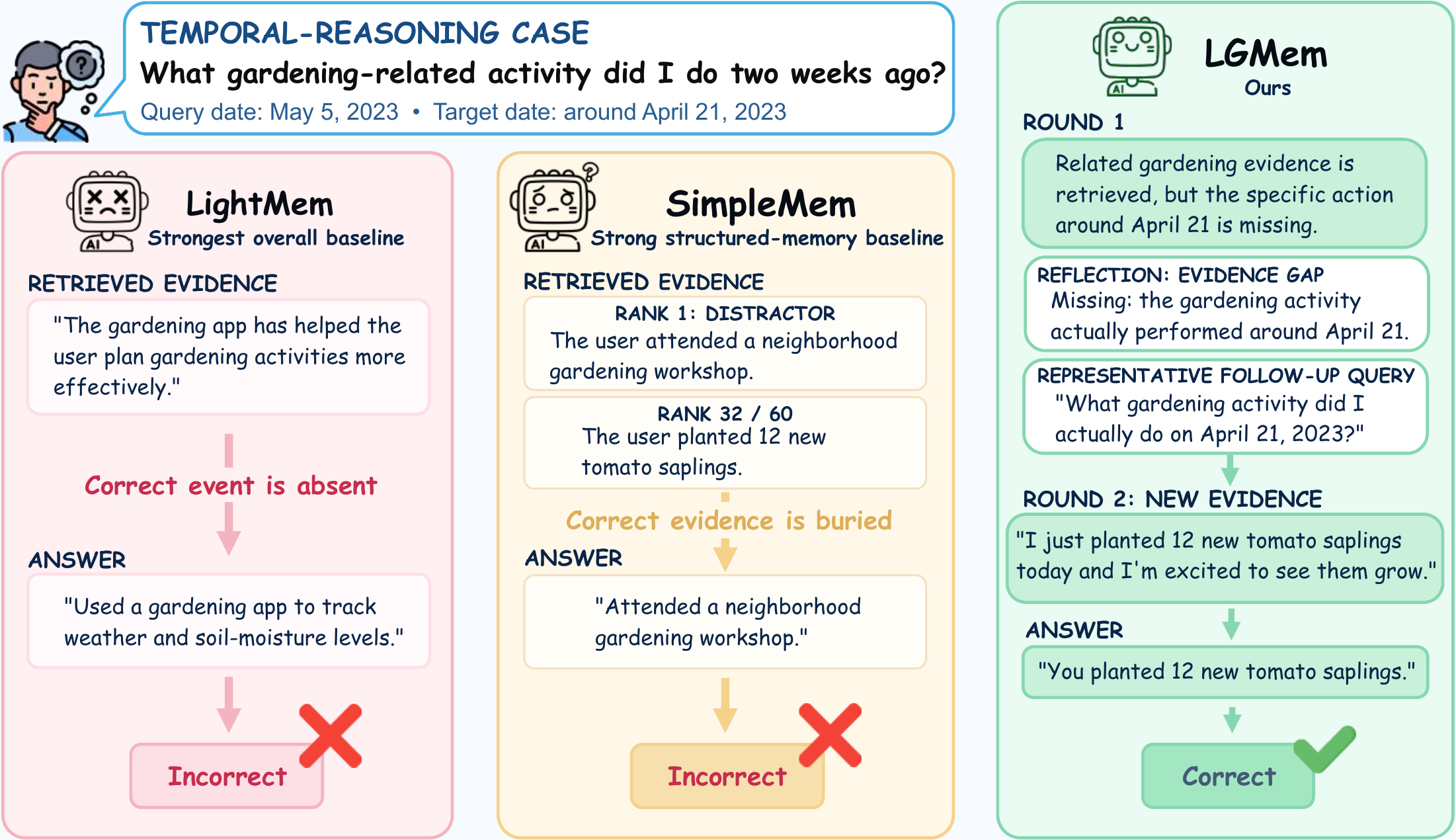}\par
  \nointerlineskip
  \renewcommand{\figurename}{Figure}
  \caption{A case study of reflection-guided retrieval on LongMemEval-S. LGMem recovers an answer-bearing event missed or under-ranked by one-shot baselines through a targeted second-round query.}
  \label{fig:case-temporal-retrieval}
\end{figure}

Figure~\ref{fig:case-temporal-retrieval} presents a case in which LightMem misses the answer-bearing event and SimpleMem ranks it below a distractor. Starting from similarly incomplete evidence, LGMem identifies the temporal gap and recovers the event with a targeted second-round query. The recovered evidence supports the correct answer, illustrating how stateful reflection improves evidence completeness when initial retrieval is insufficient. Appendix~\ref{app:retrieval-case} provides a complementary case of initial cross-session evidence coverage.

\section{Related Work}
\label{sec:related-work}

\paragraph{Long-term memory management and compression.}
Long-term memory research supports sustained agent interaction through experience retention, continuous updating, and selective preservation~\citep{park2023generative,zhong2024memorybank}. For storage management, MemGPT~\citep{packer2023memgpt}, MemoryOS~\citep{kang2025memoryos}, and MemOS~\citep{li2025memos} manage limited contexts and external memory through tiered storage or unified scheduling. For content organization, LightMem~\citep{fang2026lightmem} uses topic-based summaries and offline consolidation, SimpleMem~\citep{liu2026simplemem} improves information density through semantic compression, SeCom~\citep{pan2025secom} combines dialogue segmentation and compression-based denoising to improve retrieval, and MEM1~\citep{zhou2026mem1} learns a compact state for both memory and reasoning. By contrast, LGMem retains raw dialogue evidence rather than replacing it with summaries or compact states. It organizes this evidence through non-generative incremental graph construction and gathers query-specific evidence through reflection-guided iterative access.

\paragraph{Structured memory and graph indexing.}
Structured memory connects dispersed information through relations and hierarchies. The graph variant of Mem0~\citep{chhikara2025mem0} and A-MEM~\citep{xu2025amem} organize memory through explicit relations or dynamic links; Zep~\citep{rasmussen2025zep} and APEX-MEM~\citep{banerjee2026apexmem} further address temporal evolution. Multi-view relations and higher-order associations expand graph memory representations~\citep{jiang2026magma,yue2026hypermem}, while MemGAS~\citep{xu2026memgas} and StructMem~\citep{xu2026structmem} strengthen evidence associations through multi-granularity or hierarchical structures. Related graph retrieval research also uses structural propagation for associative access~\citep{gutierrez2025hipporag2}. LinearRAG~\citep{zhuang2026linearrag} organizes entities, sentences, and segments as two relation-free bipartite graphs and ranks segments using personalized PageRank. Inspired by this relation-free indexing design, LGMem connects anchors, sentences, and segments without explicit relation extraction. Unlike LinearRAG, LGMem builds a unified three-layer graph with both entity and keyword anchors and retrieves evidence through query-activated local multi-hop propagation and segment-level score aggregation rather than personalized PageRank.

\paragraph{Query-driven retrieval and reflective access.}
Query-driven access adapts memory selection to information needs. Mnemis~\citep{tang2026mnemis} supplements similarity retrieval with hierarchical selection; IRCoT~\citep{trivedi2023ircot} and Self-RAG~\citep{asai2024selfrag} combine retrieval with chain-of-thought reasoning and evaluation of evidence and generated content, respectively. For long-term memory, MRAgent~\citep{ji2026mragent} and REMem~\citep{shu2026remem} collect evidence through iterative graph exploration and retrieval, while Hindsight~\citep{latimer2026hindsight} combines retrieval and reflection through memory operations. By comparison, LGMem decouples graph retrieval from reflection: lightweight local propagation gathers evidence, while stateful reflection maintains an explicit query state of supported facts, temporal relations, and unresolved gaps across rounds. This state drives targeted follow-up queries without requiring LLM-controlled graph traversal.

\section{Conclusion}
\label{sec:conclusion}

We introduce LGMem, a long-term dialogue memory framework that combines lightweight incremental construction with reflection-guided iterative retrieval.
LGMem retains raw dialogue evidence without LLM calls during memory construction and uses stateful reflection to identify evidence gaps and guide iterative retrieval across sessions at query time. Experiments on LongMemEval-S and BEAM show that
LGMem achieves better overall answer quality than existing baselines and a competitive trade-off between answer quality and generative memory-processing costs.

\subsection*{AI use statement}

During the preparation of this manuscript, the authors used large language models (LLMs) for language polishing, including wording refinement and improvements to clarity and readability. LLMs were not used to generate research ideas, develop the methodology or experimental design, produce the reported results, or draw scientific conclusions. The authors have reviewed and edited all such content and take full responsibility for the final manuscript.
\subsection*{Ethics statement}

Our experiments use existing LongMemEval-S and BEAM benchmarks and involve no collection of new user data. Long-term memory systems may retain sensitive dialogue content, requiring careful attention to privacy and data protection in real-world deployment.

\subsection*{Reproducibility statement}

Appendices~\ref{app:implementation}--\ref{app:prompts} provide the stateful access algorithm, key parameters,
experimental configurations, evaluation metrics, and prompt templates. Our code and instructions for reproducing the main results are available at \url{https://github.com/zhangzhp56/LGMem}.

\bibliography{iclr2027_conference}
\bibliographystyle{iclr2027_conference}

\clearpage
\appendix
\raggedbottom

\section{Algorithms and State Management}
\label{app:implementation}

\subsection{Stateful Access Procedure}
\label{app:stateful-access}

Algorithm~\ref{alg:iterative-access} details LGMem's stateful access and answer-generation procedure. Scoring and state-update rules are defined in Appendix~\ref{app:key-settings}.

\begin{lgmalgorithm}{Bounded stateful graph access and answer generation.}{alg:iterative-access}
\begin{tabularx}{\linewidth}{@{}>{\raggedleft\arraybackslash}p{1.5em}@{\hspace{0.7em}}X@{}}
\multicolumn{2}{@{}l}{\textbf{Input:} question $q$ with time reference $\tau_q$, graph $\mathcal{G}$, evidence limits $K,K_f$,} \\
\multicolumn{2}{@{}l}{\hspace{3.4em}filter threshold $T_f$, round/query limits $R,K_q$, context limits $C_r,C_a$,} \\
\multicolumn{2}{@{}l}{\hspace{3.4em}and confidence thresholds $\theta_c,\theta_i$} \\
\multicolumn{2}{@{}l}{\textbf{Output:} answer $\hat y$} \\
\midrule
\algline{1}{Initialize $\mathcal{P}\leftarrow\emptyset$, $\mathcal{B}\leftarrow\emptyset$, $\mathcal{S}\leftarrow\emptyset$, and $\mathcal{H}\leftarrow[\,]$; set $\mathcal{Q}^{(1)}\leftarrow\{q\}$ and $\mathcal{I}_{\mathrm{keep}}\leftarrow\bot$.}
\algline{2}{\textbf{for} round $r=1,\ldots,R$ \textbf{do}}
\algline{3}{\algindent For each $q'\in\mathcal{Q}^{(r)}$, retrieve $K$ segments and their supporting sentences; merge unblocked items into $\mathcal{P}$ by stable identifier and record repeated retrievals.}
\algline{4}{\algindent Append $\mathcal{Q}^{(r)}$ to $\mathcal{H}$ and rank $\mathcal{P}$ by best rank and the repeated-hit bonus.}
\algline{5}{\algindent Construct a numbered evidence view $\mathcal{X}^{(r)}$ subject to the reflection context limit $C_r$.}
\algline{6}{\algindent \textbf{if} $r>1$ and $|\mathcal{P}|>T_f$ \textbf{then}}
\algline{7}{\algindent\algindent $\mathcal{I}_{\mathrm{keep}}\leftarrow\textsc{Filter}(q,\mathcal{X}^{(r)},K_f)$, with initially top-ranked and repeatedly retrieved items protected.}
\algline{8}{\algindent \textbf{end if}}
\algline{9}{\algindent $\mathcal{R}_r\leftarrow\textsc{Reflect}(q,\tau_q,\mathcal{X}^{(r)},\mathcal{S},\mathcal{H})$.}
\algline{10}{\algindent Add items judged irrelevant with confidence at least $\theta_i$ to $\mathcal{B}$, remove them from $\mathcal{P}$, and merge $\mathcal{R}_r$ into $\mathcal{S}$.}
\algline{11}{\algindent \textbf{if} $\mathcal{R}_r.\textit{can\_answer}$ and $\mathcal{R}_r.\textit{confidence}\geq\theta_c$ \textbf{then break}.}
\algline{12}{\algindent Let $\mathcal{Q}^{(r+1)}$ contain at most $K_q$ normalized, nonempty subqueries from $\mathcal{R}_r$ that do not occur in $\mathcal{H}$.}
\algline{13}{\algindent \textbf{if} $\mathcal{Q}^{(r+1)}=\emptyset$, or $r>1$ and this round added no new evidence, \textbf{then break}.}
\algline{14}{\textbf{end for}}
\algline{15}{Select up to $K_f$ ranked items from $\mathcal{P}$, restricted to $\mathcal{I}_{\mathrm{keep}}$ when it is not $\bot$, to form $\mathcal{X}_q^{\mathrm{raw}}$ subject to $C_a$; set $\mathcal{S}_q\leftarrow\mathcal{S}$.}
\algline{16}{Time-normalize $\mathcal{X}_q^{\mathrm{raw}}$ using each evidence timestamp to obtain $\mathcal{X}_q$; \textbf{return} $\hat y\leftarrow\operatorname{Gen}(q,\tau_q,\mathcal{X}_q,\mathcal{S}_q;C_a)$.}
\end{tabularx}
\end{lgmalgorithm}

\subsection{Scoring, Evidence Fusion, and Validation}
\label{app:key-settings}

\paragraph{Segment ranking.}
The graph evidence score $g(d_k)$ is the sum of at most the top $K_g$ supporting-sentence scores in the segment divided by $\log(2+|d_k|_{\mathrm{tok}})$, where $|d_k|_{\mathrm{tok}}$ is the segment's token length.
For each retrieval query, graph evidence scores and dense similarities are normalized separately. For scores $x_k$ of either type, we use
\begin{equation*}
    \widetilde{x}_k=\frac{x_k-\min_j x_j}{\max_j x_j-\min_j x_j}.
\end{equation*}
If all scores of a type are equal, their normalized values are set to $1$; a segment without a graph evidence score receives $0$ for that term. The dialogue-recency score $\rho(d_k)$ linearly maps segment order in the dialogue history into $[0,1]$: the earliest segment receives $0$, the latest $1$, and a single segment $0$. The graph evidence coefficient is fixed at $1$, and auxiliary coefficients follow Table~\ref{tab:app-shared-config}.

\paragraph{Cross-round evidence fusion.}
Each pool item records a stable identifier, raw text, best rank across queries $r_{\min}(e)$, and hit count $n_{\mathrm{hit}}(e)$; identifiers are segment or sentence IDs. After duplicate evidence is merged by identifier, its fusion score is
\begin{equation}
    \psi(e)=\frac{1}{r_{\min}(e)}+\beta\log n_{\mathrm{hit}}(e),
    \label{eq:evidence-fusion}
\end{equation}
Here, $\beta\geq0$ controls the logarithmic repeated-hit bonus. Both reflection views and final evidence selection use this ranking.

Filtering changes only the evidence view presented to the controller and does not delete items from the accumulated pool. The retained identifiers in $\mathcal{I}_{\mathrm{keep}}$ constrain final evidence selection, whereas evidence blocked as irrelevant is removed from subsequent retrieval.

\paragraph{Cross-round state merging.}
The system merges facts retained from previous rounds with newly extracted facts and deduplicates them by text. Structured records are deduplicated by their date, subject, and value fields. Nonempty draft-answer and evidence-gap fields from the current round replace their previous values; otherwise, the previous values are retained. Newly blocked identifiers accumulate as $\mathcal{B}^{(r)}=\mathcal{B}^{(r-1)}\cup\Delta\mathcal{B}^{(r)}$.

\paragraph{Output validation.}
Reflection prompts number current evidence as $[1],[2],\ldots$. After parsing and index validation, the current-round mapping converts these indices to stable identifiers for blocking, reordering, and evidence references in the state. Repeated subqueries are removed before the next retrieval round.

\section{Implementation Settings and Complexity}

\subsection{Key Configurations}
\label{app:key-configurations}

Table~\ref{tab:app-shared-config} summarizes the key LGMem settings shared across benchmarks. Figure~\ref{fig:reflection-round-ablation} reports the effect of varying the maximum reflection depth.

\begin{table}[H]
  \centering
  \renewcommand{\tablename}{Table}
  \caption{Key LGMem implementation settings.}
  \label{tab:app-shared-config}
  \fontsize{8.0pt}{9.6pt}\selectfont
  \setlength{\tabcolsep}{4.0pt}
  \begin{tabularx}{\textwidth}{@{}>{\raggedright\arraybackslash}p{0.25\textwidth}X@{}}
    \toprule
    \textbf{Component} & \textbf{Setting} \\
    \midrule
    Anchor extraction & spaCy \texttt{en\_core\_web\_trf} NER and sentence-level TextRank. \\
    Embedding & \texttt{all-MiniLM-L6-v2}~\citep{reimers2019sentencebert}. \\
    Anchor activation & Up to 32 semantic seeds with a cosine similarity threshold of 0.4, with the top 3 dense sentence seeds as fallback. \\
    Propagation & 2 hops; at most 3 sentences per anchor; top-3 sentence aggregation with logarithmic length penalty. \\
    Segment ranking & Graph/dense/dialogue-recency weights 1.0/0.15/0.05. \\
    Reflection & At most 3 rounds and 3 new subqueries per round; answer-confidence threshold 0.75; irrelevant-block threshold 0.85. \\
    Evidence pool & Preserve initial top-5; repeated-hit bonus 0.15; append up to 5 supporting-sentence items per base retrieval. \\
    Generation & Temperature 0 for reflection, filtering and final answers. \\
    \bottomrule
  \end{tabularx}
\end{table}

Table~\ref{tab:app-effective-config} reports candidate segment counts $K$, final evidence counts $K_f$, and reflection and answer limits for each benchmark. LongMemEval-S uses the same settings for GPT-5.6-Luna and Qwen3.6-27B-FP8.

\begin{table}[H]
  \centering
  \renewcommand{\tablename}{Table}
  \caption{LGMem evidence and generation limits. Input and output limits are measured in characters and tokens, respectively.}
  \label{tab:app-effective-config}
  \fontsize{8.0pt}{9.6pt}\selectfont
  \setlength{\tabcolsep}{3.0pt}
  \begin{tabularx}{\textwidth}{@{}>{\raggedright\arraybackslash}X*{3}{>{\centering\arraybackslash}p{0.20\textwidth}}@{}}
    \toprule
    \textbf{Benchmark} & \textbf{$K/K_f$} & \textbf{Reflection} & \textbf{Answer} \\
    \midrule
    LongMemEval-S & 15/25 & 24K/2048 & 32K/512 \\
    BEAM-100K/500K/1M & 30/20 & 64K/4000 & 64K/1024 \\
    \bottomrule
  \end{tabularx}
\end{table}

Here, $K$ controls the number of segments retrieved by each query, whereas $K_f$
caps the final evidence selected from the pool accumulated across queries and
rounds; hence, $K_f$ can exceed $K$. Appendix~\ref{app:retrieval-k-sensitivity}
reports sensitivity to both budgets on BEAM-100K.

\subsection{Complexity}
\label{app:complexity}

Let $N_a,N_s,N_d$ denote the numbers of anchors, sentences, and segments, respectively, $M$ the number of edges, $d$ the embedding dimension, and $\Delta\mathcal{V}_t$ and $\Delta\mathcal{L}_t$ the new nodes and links introduced by the incoming session.
After text extraction for the new session, appending the graph structure requires
$O(|\Delta\mathcal{V}_t|+|\Delta\mathcal{L}_t|)$ work; embeddings are encoded and cached on first access.
Storage for raw text, provenance fields, graph structure, and all cached embeddings is
$O(B_{\mathrm{text}}+M+(N_a+N_s+N_d)d)$, where $B_{\mathrm{text}}$ is the size of text and provenance fields.
With cached node embeddings, worst-case global similarity computation for one base retrieval is $O((N_a+N_s+N_d)d)$. Local propagation additionally scans active-node adjacency lists and performs candidate selection and ranking; the hop and per-anchor sentence limits bound traversal breadth, while the actual scan volume depends on node degrees. Stateful access executes at most $1+(R-1)K_q$ base queries, with at most one reflection call per round.

\section{Evaluation Protocol}
\label{app:protocol}

\subsection{Datasets and Metrics}
\label{app:datasets-metrics}

\paragraph{LongMemEval-S.}
LongMemEval-S~\citep{wu2025longmemeval} contains 500 QA instances, each paired with a user--assistant history of approximately 50 sessions and 115K tokens. Its six abilities cover single-session user facts, single-session assistant information, single-session preferences, multi-session reasoning, temporal reasoning, and knowledge updates. Questions may require locating evidence across sessions, interpreting temporal references, or resolving information that changes over time. Each method receives the ordered dialogue history with speaker labels and timestamps, the question, and the question date when available. Category labels and answer-session identifiers are retained only as evaluation metadata and are not included in model prompts.

\paragraph{BEAM.}
We evaluate BEAM~\citep{tavakoli2026beam} at history lengths of 100K, 500K, and 1M tokens. Each evaluated dialogue is paired with 20 questions spanning ten abilities: abstention, contradiction resolution, event ordering, information extraction, instruction following, knowledge updates, multi-session reasoning, preference following, summarization, and temporal reasoning. These settings test memory access and reasoning as the dialogue history grows while preserving a common set of abilities across scales.

\paragraph{Evaluation metrics.}
For LongMemEval-S, the primary metric is binary judge accuracy under the official yes/no correctness prompt, using GPT-4o-mini as the evaluator. For BEAM, GPT-4.1-mini applies the official category-specific protocol: event ordering uses normalized Kendall $\tau$, while the other nine abilities use rubric scores of $0$, $0.5$, or $1$. Scores are first averaged within each dialogue and then macro-averaged across abilities. For both datasets, token F1 measures normalized token overlap with the reference answer and is reported as a diagnostic metric rather than the primary score. Table~\ref{tab:app-datasets} summarizes the evaluated settings.

\begin{table}[H]
  \centering
  \renewcommand{\tablename}{Table}
  \caption{Dataset statistics and primary evaluation metrics.}
  \label{tab:app-datasets}
  \fontsize{7.8pt}{9.3pt}\selectfont
  \setlength{\tabcolsep}{2.8pt}
  \begin{tabularx}{\textwidth}{@{}>{\raggedright\arraybackslash}p{0.18\textwidth}>{\raggedright\arraybackslash}p{0.20\textwidth}>{\centering\arraybackslash}p{0.16\textwidth}>{\centering\arraybackslash}p{0.10\textwidth}X@{}}
    \toprule
    \textbf{Dataset} & \textbf{Evaluation size} & \textbf{History tokens} & \textbf{Abilities} & \textbf{Primary metric} \\
    \midrule
    LongMemEval-S & 500 QA & $\sim$115K & 6 & Judge accuracy \\
    BEAM-100K & 20 chats / 400 QA & 100K & 10 & Official macro score \\
    BEAM-500K & 35 chats / 700 QA & 500K & 10 & Official macro score \\
    BEAM-1M & 35 chats / 700 QA & 1M & 10 & Official macro score \\
    \bottomrule
  \end{tabularx}
\end{table}

\subsection{Answer Generation and Cost Accounting}
\label{app:shared-beam-answer}

Prompt~\ref{prm:lme-answer} specifies LGMem's answer template for LongMemEval-S. For BEAM, all methods use the shared answer template in Prompt~\ref{prm:beam-answer}. Unless otherwise specified, we report generative tokens and model calls for memory construction and query-time reasoning, excluding final answer generation and evaluation. Because all questions in a BEAM dialogue use the same constructed memory, its construction cost is counted once per dialogue.

\section{Baseline Implementations}
\label{app:baseline-implementations}

\subsection{Baseline Methods}

Dense RAG retrieves raw dialogue units by embedding similarity. LinearRAG~\citep{zhuang2026linearrag} uses relation-free graph indexing over entities, sentences, and segments, while RAPTOR~\citep{sarthi2024raptor} organizes clustered summaries in a retrieval tree. MAGMA~\citep{jiang2026magma} constructs a temporal relational graph over dialogue messages. LightMem~\citep{fang2026lightmem} combines topic segmentation, compression, and offline consolidation; SimpleMem~\citep{liu2026simplemem} uses semantically compressed memory with adaptive multi-view retrieval; and MemGAS~\citep{xu2026memgas} associates multiple memory granularities in a graph and filters retrieved evidence. MRAgent~\citep{ji2026mragent} iteratively explores a Cue--Tag--Content graph to reconstruct relevant memories, while REMem-I~\citep{shu2026remem} uses iterative tool selection to retrieve evidence from a temporal memory graph.

\subsection{Retrieval and Answer Configurations}
\label{app:baseline-configurations}

Table~\ref{tab:app-baselines} reports the key parameters that determine each baseline's outputs. Parameter selection follows the original paper and official code whenever their settings apply to the target dataset. If no target-dataset configuration is available, we preserve the published memory and retrieval procedure and introduce only the input-unit or evaluation-interface adaptation required by the benchmark. MiniLM is shared across baselines to control the encoder, except that MemGAS retains its official Contriever to avoid changing its retrieval pipeline; the final-answer template is shared across methods on BEAM. All BEAM scales use the same frozen settings and differ only in history length and evaluation instances. RAPTOR has no official LongMemEval-S preprocessing, so we follow the MemGAS LongMemEval comparison by treating each session as a leaf and apply the official RAPTOR tree construction above it; BEAM retains the official 100-token leaves. LongMemEval-S uses GPT-5.6-Luna and Qwen3.6-27B-FP8; the main BEAM comparison uses GPT-5.6-Luna, with the BEAM-100K Qwen results reported in Appendix~\ref{app:beam100k-qwen}.

\begin{table}[H]
  \centering
  \renewcommand{\tablename}{Table}
  \caption{Key baseline configurations and adaptation rationale.}
  \label{tab:app-baselines}
  \fontsize{7.7pt}{10.0pt}\selectfont
  \renewcommand{\arraystretch}{1.12}
  \setlength{\tabcolsep}{3.3pt}
  \begin{tabularx}{\textwidth}{@{}>{\raggedright\arraybackslash}p{0.31\textwidth}X@{}}
    \toprule
    \textbf{Method / dataset} & \textbf{Key configuration and source} \\
    \midrule
    Dense RAG / LongMemEval-S~\citep{lewis2020rag} & Retrieval-only control over raw messages from both roles; MiniLM cosine top-10; 32K-character answer context; source identifiers hidden. \\
    LinearRAG / LongMemEval-S~\citep{zhuang2026linearrag} & Official graph pipeline with MiniLM replacing the upstream encoder; top-5 evidence; 32K-character answer context. \\
    LinearRAG / BEAM~\citep{zhuang2026linearrag} & Official graph pipeline over user--assistant dialogue pairs; MiniLM top-5 evidence; 64K-character answer context. \\
    RAPTOR / LongMemEval-S~\citep{sarthi2024raptor} & Official tree construction applied to session-level leaves following the MemGAS LongMemEval treatment; 256-token cluster summaries; MiniLM top-6 collapsed-tree retrieval; 16K-token answer context. \\
    MAGMA / LongMemEval-S~\citep{jiang2026magma} & Fair adaptation of its message-level temporal graph; question-only routing and MiniLM top-20; oracle fields excluded. \\
    Dense RAG / BEAM & Dataset-native retrieval-only control over raw user--assistant pairs; MiniLM cosine top-5; 64K-character answer context. \\
    RAPTOR / BEAM~\citep{sarthi2024raptor} & Official 100-token leaves and 256-token cluster summaries; MiniLM top-6 collapsed-tree retrieval with a 16K-token retrieval budget; 64K-character shared answer context. \\
    MAGMA / BEAM~\citep{jiang2026magma} & Per-chat message graph; question-only routing; MiniLM top-20; 4,200-token evidence budget; oracle fields excluded. \\
    LightMem / LongMemEval-S~\citep{fang2026lightmem} & Official memory pipeline and repository settings, including LLMLingua2 preprocessing. \\
    LightMem / BEAM & Cross-dataset transfer preserving the official user-only persistent-memory extraction, LLMLingua2, topic segmentation, and offline consolidation; MiniLM top-20; one memory per chat shared by its questions. \\
    SimpleMem / LongMemEval-S~\citep{liu2026simplemem} & Paper-aligned 40-turn windows with overlap 1; semantic/keyword/structured retrieval budgets 25/5/5; MiniLM. \\
    SimpleMem / BEAM & Paper-aligned transfer using 20-turn windows with overlap 5 and adaptive retrieval of 3--20 memories; MiniLM. \\
    MemGAS~\citep{xu2026memgas} & Official multi-granularity pipeline and Contriever top-3 retrieval; the BEAM transfer uses one graph per chat and adapts only the evidence-filtering prompt. \\
    MRAgent / LongMemEval-S and BEAM~\citep{ji2026mragent} & Official memory pipeline and repository settings; user-only construction; MiniLM; $K_1=80$, $K_2=20$; up to 8 rounds and 50 tool calls per question. \\
    REMem-I / LongMemEval-S and BEAM~\citep{shu2026remem} & Official memory pipeline with session-level extraction; MiniLM; up to 3 agent steps; retrieval/linking/QA top-$k$: 200/5/10. \\
    \bottomrule
  \end{tabularx}
\end{table}

\paragraph{Reflection strategy comparison.}
For the comparison in Table~\ref{tab:reflection-strategies}, we implement IRCoT and Self-RAG on the LGMem graph. IRCoT interleaves reasoning and retrieval, using intermediate reasoning sentences as queries to retrieve up to $k$ segments per step. Self-RAG uses up to 15 candidate segments and three generation steps, with prompt-based evaluation of relevance, support, and utility.

\section{Additional Results and Analysis}
\label{app:additional-results}

\subsection{Category-Level Results}
\label{app:category-results}

Table~\ref{tab:category-results} reports category-level results on LongMemEval-S and BEAM-100K. For LongMemEval-S, Tmp., Mul., KU, Sgl-U, Sgl-A, and Pref. denote temporal reasoning, multi-session reasoning, knowledge updates, single-session user facts, single-session assistant information, and single-session preferences. For BEAM, ABS, CR, EO, IE, IF, KU, MSR, PF, SUM, and TR denote abstention, contradiction resolution, event ordering, information extraction, instruction following, knowledge updates, multi-session reasoning, preference following, summarization, and temporal reasoning. Avg. is the official overall score reported in Tables~\ref{tab:longmemeval-results} and~\ref{tab:beam-results}.

\begin{table}[H]
  \centering
  \renewcommand{\tablename}{Table}
  \caption{Category-level QA scores (\%) on LongMemEval-S (Judge accuracy) and BEAM-100K (official macro score) with
  GPT-5.6-Luna. Best results within each column are bold; second-best results are underlined.}
  \label{tab:category-results}
  \renewcommand{\arraystretch}{1.16}
  \fontsize{8.1pt}{10pt}\selectfont
  \setlength{\tabcolsep}{3.0pt}
  \begin{tabularx}{\textwidth}{@{}X*{7}{>{\centering\arraybackslash}p{41pt}}@{}}
    \toprule
    \rowcolor{datasetband}\multicolumn{8}{c}{\textit{(a) LongMemEval-S}} \\
    \midrule
    \textbf{Method}
      & \textbf{Tmp.} & \textbf{Mul.} & \textbf{KU}
      & \textbf{Sgl-U} & \textbf{Sgl-A} & \textbf{Pref.} & \textbf{Avg.} \\
    \midrule
    Dense RAG & 51.13 & 50.38 & 71.79 & 90.00 & 92.86 & 30.00 & 63.00 \\
    LinearRAG & 48.87 & 35.34 & 70.51 & 82.86 & 92.86 & 33.33 & 57.40 \\
    RAPTOR & 36.09 & 47.37 & 73.08 & 78.57 & \underline{94.64} & 23.33 & 56.60 \\
    MAGMA & 61.65 & 41.35 & 85.90 & 81.43 & 89.29 & 6.67 & 62.60 \\
    LightMem & \textbf{84.96} & \underline{75.94} & \underline{88.46} & \underline{92.86} & 33.93 & 20.00 & 74.60 \\
    SimpleMem & 60.15 & \textbf{80.45} & 79.49 & \underline{92.86} & 50.00 & \underline{50.00} & 71.40 \\
    MemGAS & 73.68 & 54.89 & 64.10 & 87.14 & \textbf{96.43} & 40.00 & 69.60 \\
    MRAgent & 76.69 & \underline{75.94} & 79.49 & 90.00 & 42.86 & \textbf{60.00} & 74.00 \\
    REMem-I & \underline{79.70} & 67.67 & 87.18 & \textbf{94.29} & 89.29 & 43.33 & \underline{78.60} \\
    \textbf{LGMem (Ours)} & \underline{79.70} & 72.18 & \textbf{92.31} & \textbf{94.29} & \underline{94.64} & 33.33 & \textbf{80.60} \\
    \bottomrule
  \end{tabularx}

  \vspace{7pt}
  \setlength{\tabcolsep}{2.2pt}
  \begin{tabularx}{\textwidth}{@{}p{60pt}*{10}{>{\centering\arraybackslash}X}
    @{\hspace{10pt}}>{\centering\arraybackslash}p{24.5pt}@{}}
    \toprule
    \rowcolor{datasetband}\multicolumn{12}{c}{\textit{(b) BEAM-100K}} \\
    \midrule
    \textbf{Method}
      & \textbf{ABS} & \textbf{CR} & \textbf{EO} & \textbf{IE}
      & \textbf{IF} & \textbf{KU} & \textbf{MSR} & \textbf{PF}
      & \textbf{SUM} & \textbf{TR} & \textbf{Avg.} \\
    \midrule
    Dense RAG & \underline{85.00} & 54.69 & 27.60 & 64.01 & 52.50 & 45.00 & \underline{63.57} & 81.25 & 31.43 & 37.50 & 54.25 \\
    LinearRAG & 80.00 & 59.38 & 39.48 & \underline{73.96} & 56.88 & 36.25 & 55.57 & \underline{86.88} & 37.92 & 36.25 & 56.26 \\
    RAPTOR & 72.50 & 56.88 & 28.06 & 53.80 & 47.50 & 36.25 & 37.27 & 78.75 & 21.61 & 38.12 & 47.07 \\
    MAGMA & 77.50 & 60.31 & \underline{40.66} & 61.88 & 51.25 & 43.75 & 48.90 & \textbf{88.12} & 40.86 & 54.37 & 56.76 \\
    LightMem & 83.75 & 64.38 & 37.61 & 51.25 & 35.62 & 42.50 & 48.55 & 69.38 & 19.75 & 60.62 & 51.34 \\
    MemGAS & 72.50 & 66.88 & 36.60 & 71.88 & 58.75 & \textbf{57.50} & 58.49 & 78.75 & \textbf{59.70} & 50.00 & \underline{61.10} \\
    SimpleMem & 72.50 & 60.00 & 34.83 & 71.98 & 55.00 & 41.25 & 55.83 & 72.50 & 33.45 & 58.75 & 55.61 \\
    MRAgent & 57.50 & 50.00 & 20.82 & 59.58 & \underline{62.50} & \underline{55.62} & \textbf{71.47} & 79.38 & 50.70 & 57.50 & 56.51 \\
    REMem-I & \textbf{87.50} & \underline{71.88} & 20.73 & 62.19 & 49.38 & 50.00 & 53.49 & 75.62 & 45.04 & \underline{66.25} & 58.21 \\
    \textbf{LGMem (Ours)} & 76.25 & \textbf{75.62} & \textbf{44.97} & \textbf{76.98} & \textbf{64.38} & \textbf{57.50} & 61.38 & 85.00 & \underline{50.95} & \textbf{78.12} & \textbf{67.12} \\
    \bottomrule
  \end{tabularx}
\end{table}

On LongMemEval-S, LGMem achieves the highest Judge accuracy on knowledge updates and ties REMem-I for first on single-session user facts. On BEAM-100K, LGMem performs best on contradiction resolution, event ordering, and temporal reasoning, and ties MemGAS on knowledge updates. It exceeds REMem-I, the second-best method on contradiction resolution and temporal reasoning, by 3.75 and 11.88 percentage points, respectively. These results show that LGMem is particularly effective for queries that require resolving conflicting or temporally distributed evidence. LGMem ranks third on multi-session reasoning, where global evidence integration remains an area for improvement.

\subsection{BEAM-100K Results with Qwen}
\label{app:beam100k-qwen}

We further evaluate all methods on BEAM-100K with Qwen3.6-27B-FP8 in non-thinking mode. All methods use the same shared BEAM answer prompt and the official GPT-4.1-mini evaluation protocol. Resource accounting follows the main comparison: token costs and calls include generative memory construction and query-time reasoning, but exclude final answer generation and evaluation. Table~\ref{tab:beam100k-qwen} reports the results.

\begin{table}[H]
  \centering
  \renewcommand{\tablename}{Table}
  \caption{BEAM-100K performance (\%) and generative memory-processing costs with Qwen3.6-27B-FP8. Best values are bold and second-best values are underlined; 0 denotes no generative calls in that stage, and -- indicates exclusion from resource comparisons. Final answer generation and evaluation are excluded from token costs.}
  \label{tab:beam100k-qwen}
  \fontsize{8.2pt}{9.8pt}\selectfont
  \setlength{\tabcolsep}{3.6pt}
  \renewcommand{\arraystretch}{1.18}
  \begin{tabularx}{\textwidth}{@{\hspace{4pt}}>{\raggedright\arraybackslash}X
    *{2}{>{\centering\arraybackslash}p{27pt}}
    *{2}{>{\centering\arraybackslash}p{27pt}}
    @{\hspace{4pt}}*{2}{>{\centering\arraybackslash}p{36pt}}
    @{\hspace{4pt}}cc@{\hspace{14pt}}}
    \toprule
    \multirow{2}{*}{\textbf{Method}}
    & \multicolumn{2}{c}{{\fontsize{8pt}{9pt}\selectfont\textbf{Performance (\%) $\uparrow$}}}
    & \multicolumn{2}{c}{{\fontsize{8pt}{9pt}\selectfont\textbf{Build Tokens (M) $\downarrow$}}}
    & \multicolumn{2}{c}{{\fontsize{8pt}{9pt}\selectfont\textbf{Reasoning Tokens (M) $\downarrow$}}}
    & \multirow{2}{*}{{\fontsize{8pt}{9pt}\selectfont\textbf{Total (M) $\downarrow$}}}
    & \multirow{2}{*}{\textbf{Calls $\downarrow$}} \\
    \cmidrule(lr){2-3}\cmidrule(lr){4-5}\cmidrule(lr){6-7}
    & \textbf{Judge} & \textbf{F1}
    & \textbf{In} & \textbf{Out} & \textbf{In} & \textbf{Out} & & \\
    \midrule
    Dense RAG
      & 46.93 & 24.86
      & -- & -- & -- & -- & -- & -- \\
    LinearRAG
      & 51.37 & 26.31
      & -- & -- & -- & -- & -- & -- \\
    RAPTOR
      & 40.10 & 23.25
      & 4.412 & 1.321
      & \textbf{0} & \textbf{0}
      & 5.733 & 5,333 \\
    MAGMA
      & 50.16 & 23.91
      & 3.028 & 0.878
      & \textbf{0} & \textbf{0}
      & \underline{3.906} & 5,094 \\
    LightMem
      & 43.80 & 26.37
      & 0.552 & 0.353
      & \textbf{0} & \textbf{0}
      & \textbf{0.905} & 2,866 \\
    MemGAS
      & \underline{54.42} & \underline{27.25}
      & 4.952 & \underline{0.021}
      & 35.594 & 0.534
      & 41.102 & \textbf{564} \\
    SimpleMem
      & 46.29 & 22.90
      & 3.697 & 0.846
      & \underline{0.397} & \underline{0.189}
      & 5.128 & 1,620 \\
    MRAgent
      & 52.73 & 25.72
      & \underline{0.547} & 0.800
      & 18.880 & 0.876
      & 21.103 & 4,201 \\
    REMem-I
      & 37.48 & 22.49
      & 5.200 & 0.222
      & 3.718 & 0.203
      & 9.344 & 1,309 \\
    \textbf{LGMem (Ours)}
      & \textbf{57.33} & \textbf{30.34}
      & \textbf{0} & \textbf{0}
      & 4.993 & 0.507
      & 5.500 & \underline{771} \\
    \bottomrule
  \end{tabularx}
\end{table}

LGMem achieves the highest Judge score (57.33) and token F1 (30.34) in Table~\ref{tab:beam100k-qwen}. Compared with the second-best method, MemGAS, it improves Judge score by 2.92 percentage points and token F1 by 3.09 points while reducing generative memory-processing tokens by 86.6\%. MemGAS uses fewer calls (564 versus 771), but its longer per-call contexts result in substantially higher token consumption. LGMem also outperforms both iterative memory baselines, scoring 4.60 percentage points higher than MRAgent while using 73.94\% fewer memory-processing tokens. RAPTOR and SimpleMem have total token costs close to LGMem's 5.500M, yet their Judge scores are lower by 17.23 and 11.04 points, respectively; MAGMA uses 3.906M tokens but remains 7.17 points lower. LightMem records the lowest token cost because its user-only persistent-memory design processes only user turns, which account for 8.5\% of the original BEAM-100K dialogue tokens before memory construction (Section~\ref{app:lightmem-input-coverage}). This design reduces memory-processing cost but leaves information appearing only in assistant turns outside persistent memory, and its Judge score of 43.80 is 13.53 points below LGMem.

\subsection{User-Turn Token Coverage on BEAM}
\label{app:lightmem-input-coverage}

LightMem and MRAgent construct persistent memories from user turns only. Across BEAM-100K, BEAM-500K, and BEAM-1M, user turns account for 8.5\%, 7.0\%, and 5.4\% of the original dialogue tokens, respectively. The declining fraction indicates that user-only memory construction covers a smaller proportion of the source dialogue as history length grows. This narrower input reduces memory construction costs but excludes information appearing only in assistant turns from persistent memory.

\subsection{Statistical Uncertainty}
\label{app:statistical-uncertainty}

We use paired bootstrap resampling to quantify sampling variation in the primary Judge-score comparisons. LongMemEval-S resamples its 500 questions, while BEAM resamples complete dialogues so that questions from the same dialogue remain grouped. Each interval uses 100,000 resamples. Table~\ref{tab:app-main-bootstrap} reports LGMem's difference from the strongest baseline in each main setting.

\begin{table}[H]
  \centering
  \renewcommand{\tablename}{Table}
  \caption{Paired bootstrap 95\% confidence intervals for the primary Judge-score differences. Differences are LGMem minus the strongest baseline and are reported in percentage points.}
  \label{tab:app-main-bootstrap}
  \fontsize{8.0pt}{9.6pt}\selectfont
  \setlength{\tabcolsep}{5.0pt}
  \begin{tabularx}{\textwidth}{@{}>{\raggedright\arraybackslash}p{0.22\textwidth}>{\raggedright\arraybackslash}p{0.24\textwidth}cr@{\(,\,\)}r@{}}
    \toprule
    \textbf{Setting} & \textbf{Baseline} & \textbf{Difference} & \multicolumn{2}{c@{}}{\textbf{95\% CI}} \\
    \midrule
    LongMemEval-S (Luna) & REMem-I & 2.00 & $[-1.60$ & $5.60]$ \\
    LongMemEval-S (Qwen) & LightMem & 2.80 & $[-1.80$ & $7.40]$ \\
    BEAM-100K & MemGAS & 6.01 & $[2.11$ & $10.06]$ \\
    BEAM-500K & REMem-I & 5.02 & $[2.47$ & $7.54]$ \\
    BEAM-1M & MRAgent & 7.69 & $[5.04$ & $10.31]$ \\
    \bottomrule
  \end{tabularx}
\end{table}

On BEAM, LGMem significantly outperforms the strongest baseline at all three history lengths, with all 95\% confidence intervals excluding zero. On LongMemEval-S, LGMem also leads under both generators, by 2.00 and 2.80 percentage points, while reducing memory-processing tokens by 97.95\% and 76.47\%, respectively. These results show that LGMem improves QA performance while using fewer tokens for memory construction and access.

\subsection{Sensitivity to Evidence-Selection Budgets}
\label{app:retrieval-k-sensitivity}

$K$ controls the number of segments retrieved by each query. Because evidence
accumulates across queries and reflection rounds, the pool may grow too large;
$K_f$ limits the final evidence selected for answer generation. We vary each
budget separately in full BEAM-100K evaluations with GPT-5.6-Luna, holding the
other budget and all remaining settings fixed.

\begin{table}[H]
  \centering
  \renewcommand{\tablename}{Table}
  \caption{Sensitivity to the number of segments retrieved per query on BEAM-100K, with the final-evidence budget fixed at $K_f=20$. Tokens and calls cover retrieval and reflection; Token F1 is diagnostic.}
  \label{tab:app-retrieval-k-sensitivity}
  \fontsize{8.0pt}{9.6pt}\selectfont
  \begin{tabular*}{0.90\textwidth}{@{\extracolsep{\fill}}cccccc@{}}
    \toprule
    \textbf{Retrieved segments $K$} & \textbf{Judge (\%)} & \textbf{Token F1 (\%)} & \textbf{Query tokens (M)} & \textbf{Calls} & \textbf{Avg. rounds} \\
    \midrule
    20 & 66.49 & 30.05 & 6.04 & 840 & 1.69 \\
    30 (selected) & 67.12 & 30.26 & 6.40 & 891 & 1.68 \\
    40 & 65.78 & 29.90 & 7.09 & 979 & 1.73 \\
    \bottomrule
  \end{tabular*}
\end{table}

Across $K=20,30,40$, Judge scores stay within $1.34$ percentage points, while
query tokens increase from $6.04$M to $7.09$M. Neither alternative improves
the observed Judge score over the default $K=30$, so we retain the default.

\begin{table}[H]
  \centering
  \renewcommand{\tablename}{Table}
  \caption{Sensitivity to the final-evidence budget on BEAM-100K, with the number of segments retrieved per query fixed at $K=30$. Tokens and calls cover retrieval and reflection; Token F1 is diagnostic.}
  \label{tab:app-final-evidence-k-sensitivity}
  \fontsize{8.0pt}{9.6pt}\selectfont
  \begin{tabular*}{0.90\textwidth}{@{\extracolsep{\fill}}cccccc@{}}
    \toprule
    \textbf{Final evidence $K_f$} & \textbf{Judge (\%)} & \textbf{Token F1 (\%)} & \textbf{Query tokens (M)} & \textbf{Calls} & \textbf{Avg. rounds} \\
    \midrule
    10 & 62.40 & 29.92 & 5.20 & 1211 & 1.82 \\
    20 (selected) & 67.12 & 30.26 & 6.40 & 891 & 1.68 \\
    30 & 67.72 & 30.10 & 9.21 & 949 & 1.61 \\
    \bottomrule
  \end{tabular*}
\end{table}

In this sweep, $K_f=10$ yields a Judge score $4.72$ points below the default.
Increasing $K_f$ from 20 to 30 produces a modest observed gain of $0.60$ points
while raising query tokens from $6.40$M to $9.21$M. We therefore retain the
default $K=30,K_f=20$ as the more balanced operating point among the tested
settings.

\subsection{Runtime Analysis}
\label{app:qwen-runtime}

For the full runs, Qwen3.6-27B-FP8 was served locally with vLLM in non-thinking mode on four NVIDIA L20 GPUs. We deployed two model replicas, each using tensor parallelism across two GPUs. We determined the highest stable concurrency for each method before the full evaluation; the reported runtimes therefore characterize complete-run throughput under method-specific stable concurrency rather than single-query latency. Runtime includes memory construction or indexing, retrieval and query reasoning, and final answer generation, whereas token cost includes only generative memory construction and query reasoning.

\begin{table}[H]
  \centering
  \renewcommand{\tablename}{Table}
  \caption{Performance, token cost, and runtime on LongMemEval-S with Qwen3.6-27B-FP8. Best values are bold.}
  \label{tab:qwen-runtime}
  \fontsize{7.5pt}{9.3pt}\selectfont
  \setlength{\tabcolsep}{2.0pt}
  \renewcommand{\arraystretch}{1.14}
  \begin{tabular*}{0.96\textwidth}{@{\extracolsep{\fill}}>{\raggedright\arraybackslash}p{64pt}*{8}{c}@{}}
    \toprule
    \textbf{Metric}
      & \textbf{RAPTOR}
      & \textbf{MAGMA}
      & \textbf{MemGAS}
      & \textbf{LightMem}
      & \textbf{SimpleMem}
      & \textbf{MRAgent}
      & \textbf{REMem-I}
      & \textbf{LGMem} \\
    \midrule
    Runtime (s) $\downarrow$
      & 12,496 & 158,756 & 25,034 & 39,890 & 61,152 & 61,686 & 307,794 & \textbf{6,682} \\
    Judge Acc. (\%) $\uparrow$
      & 52.80 & 50.80 & 48.80 & 74.40 & 58.20 & 64.80 & 71.80 & \textbf{77.20} \\
    Token F1 (\%) $\uparrow$
      & 40.67 & 40.08 & 15.87 & 8.68 & 43.79 & 50.39 & 54.51 & \textbf{60.08} \\
    Token Cost (M) $\downarrow$
      & 55.329 & 119.457 & 94.409 & 26.429 & 82.914 & 120.067 & 246.567 & \textbf{6.218} \\
    \bottomrule
  \end{tabular*}
\end{table}

Table~\ref{tab:qwen-runtime} compares methods that use LLMs for memory construction or access. LGMem completes the full 500-question evaluation in 6,682 seconds, the shortest runtime among the methods shown. Compared with LightMem, which achieves the highest Judge accuracy among the baselines, LGMem gains 2.80 percentage points while reducing runtime and generative token cost by 83.2\% and 76.5\%, respectively. MAGMA requires 158,756 seconds ($23.8\times$ LGMem's runtime), whereas SimpleMem requires 61,152 seconds ($9.2\times$ LGMem's runtime). MRAgent and REMem-I take 9.2 and 46.1 times as long as LGMem, respectively. Memory construction accounts for most of these methods' generative token use: 119.46M for MAGMA, 78.72M for SimpleMem, 107.23M for MRAgent, and 241.83M for REMem-I. By contrast, LGMem builds its graph without LLM calls.

\subsection{Cross-Session Retrieval Case}
\label{app:retrieval-case}

\begin{figure}[H]
  \centering
  \includegraphics[width=\linewidth]{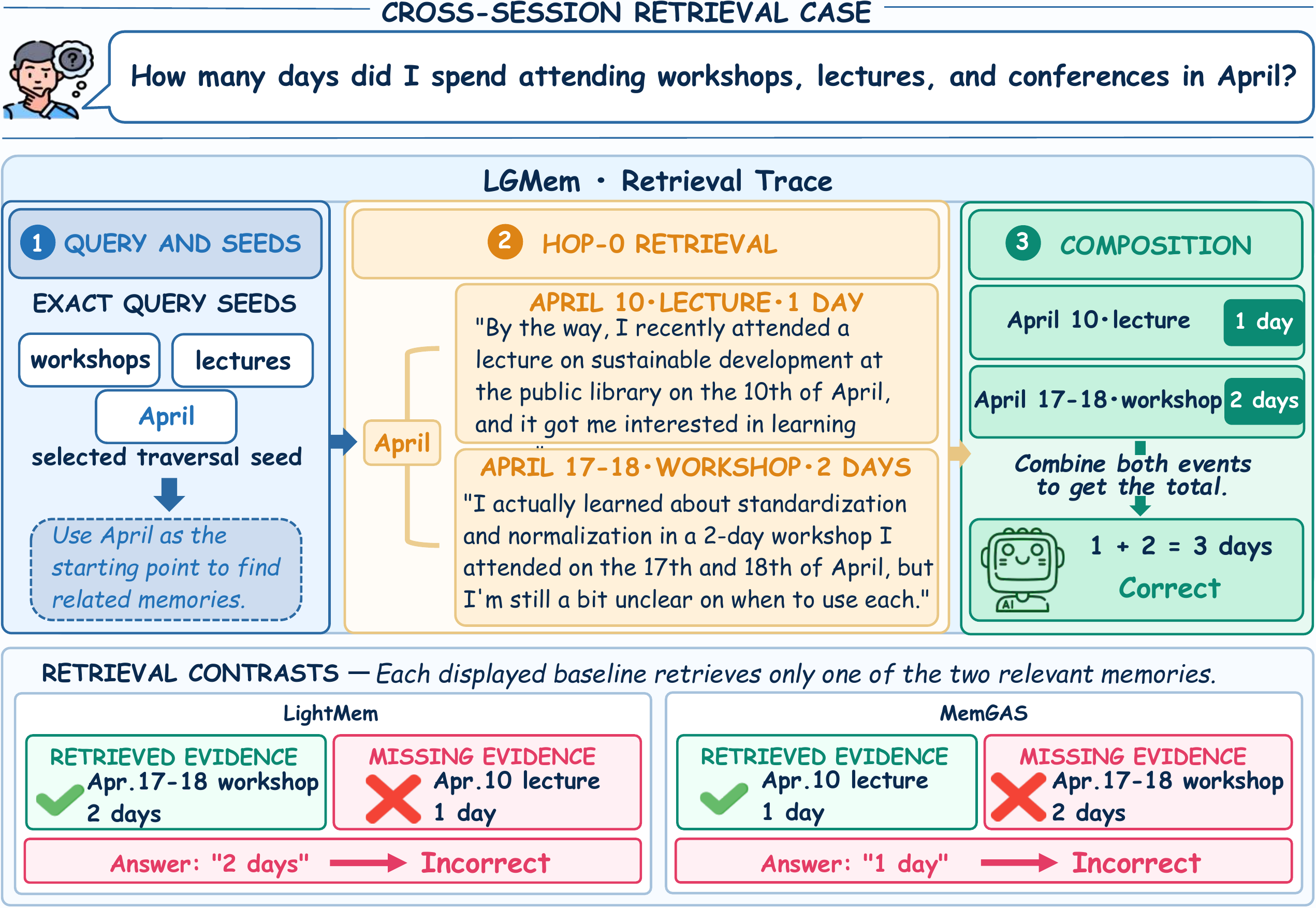}
  \caption{A case study of cross-session retrieval on LongMemEval-S. Starting from the exact \textit{April} seed, LGMem retrieves a one-day lecture and a two-day workshop from different sessions at hop 0 and composes the three-day answer. LightMem and MemGAS each retrieve only one event, while SimpleMem (not shown) retrieves both.}
  \label{fig:app-retrieval-case}
\end{figure}

Figure~\ref{fig:app-retrieval-case} illustrates a query whose answer requires combining events recorded in two different sessions. Starting from the exact \textit{April} seed, LGMem retrieves both answer-bearing sentences at hop 0: a one-day lecture on April 10 and a two-day workshop on April 17--18. Their composition supports the three-day answer. The two displayed representative baselines recover complementary subsets of this evidence and therefore undercount the total, whereas SimpleMem, which is not shown, also retrieves both events and answers correctly.

\subsection{Graph Retrieval Analysis}
\label{app:graph-retrieval-analysis}

We further investigate how anchor selection and propagation depth affect evidence retrieval on LongMemEval-S. We disable reflection and use a shared evidence budget of 4,000 tokens. Sentence coverage is computed across all 500 histories, while supporting-session recall is evaluated on the 470 answerable questions using the official annotations.

\begin{table}[H]
  \centering
  \renewcommand{\tablename}{Table}
  \caption{Effect of NER and TextRank on evidence retrieval on LongMemEval-S (\%).}
  \label{tab:anchor-selection}
  \fontsize{8.5pt}{10.2pt}\selectfont
  \setlength{\tabcolsep}{3.6pt}
  \renewcommand{\arraystretch}{1.15}
  \begin{tabular*}{0.90\textwidth}{@{\extracolsep{\fill}}lrrrr@{}}
    \toprule
    \textbf{Anchors} & \textbf{Sentence coverage} & \textbf{Structural reachability} & \textbf{Graph recall} & \textbf{Recall (4K)} \\
    \midrule
    Dense & --- & --- & --- & 91.41 \\
    NER-only & 29.40 & 66.78 & 55.21 & 92.48 \\
    TextRank-only & 82.53 & 90.47 & 88.53 & 93.49 \\
    NER + TextRank & 83.00 & 92.06 & 90.65 & 93.13 \\
    \bottomrule
  \end{tabular*}
\end{table}

\paragraph{Anchor selection.}
Sentence coverage measures the fraction of sentences linked to anchors. Structural reachability and graph recall measure the fractions of supporting sessions reachable from query seeds within the propagation limit and actually retrieved through graph propagation, respectively. Recall (4K) measures supporting-session recall under the shared evidence budget, with graph-based configurations combining graph propagation and dense retrieval.

As shown in Table~\ref{tab:anchor-selection}, adding TextRank to NER increases sentence coverage from 29.40\% to 83.00\% and graph recall from 55.21\% to 90.65\%. Adding NER to TextRank further improves graph recall by 2.12 percentage points. These results suggest that keyword anchors broaden evidence coverage, while entity anchors provide complementary paths to supporting sessions. Under the shared 4K budget, the combined configuration achieves a recall of 93.13\%, exceeding dense retrieval by 1.72 percentage points.

\begin{table}[H]
  \centering
  \renewcommand{\tablename}{Table}
  \caption{Effect of propagation depth on supporting-session recall on LongMemEval-S (\%).}
  \label{tab:propagation-depth}
  \fontsize{8.5pt}{10.2pt}\selectfont
  \setlength{\tabcolsep}{3.6pt}
  \renewcommand{\arraystretch}{1.15}
  \begin{tabular*}{0.60\textwidth}{@{\extracolsep{\fill}}lrr@{}}
    \toprule
    \textbf{Propagation depth} & \textbf{Graph recall} & \textbf{Recall (4K)} \\
    \midrule
    1 hop  & 83.37 & 94.09 \\
    2 hops & 90.65 & 93.13 \\
    3 hops & 92.67 & 93.44 \\
    4 hops & 93.30 & 93.45 \\
    \bottomrule
  \end{tabular*}
\end{table}

\paragraph{Propagation depth.}
As shown in Table~\ref{tab:propagation-depth}, increasing propagation depth from one to two hops improves graph recall by 7.28 percentage points. Further propagation yields diminishing gains, with graph recall reaching 93.30\% at four hops. Recall under the 4K budget remains relatively stable across depths, ranging from 93.13\% to 94.09\%. These results indicate that multi-hop propagation expands access to supporting evidence, while evidence ranking and budget allocation influence which sources are ultimately retained.

\subsection{BEAM Module Ablations}
\label{app:beam-module-ablations}

\begin{table}[H]
  \centering
  \renewcommand{\tablename}{Table}
  \caption{Module ablations on BEAM-1M with GPT-5.6-Luna across 35 histories and 700 questions.}
  \label{tab:beam-module-ablations}
  \fontsize{8.5pt}{10.2pt}\selectfont
  \setlength{\tabcolsep}{3.6pt}
  \renewcommand{\arraystretch}{1.15}
  \begin{tabular*}{0.60\textwidth}{@{\extracolsep{\fill}}lrr@{}}
    \toprule
    \textbf{Variant} & \textbf{Judge (\%) $\uparrow$} & \textbf{$\Delta$ (pp)} \\
    \midrule
    LGMem & \textbf{66.33} & --- \\
    \quad w/o NER & 64.72 & $-1.61$ \\
    \quad w/o TextRank & 63.30 & $-3.03$ \\
    \quad w/o Multi-hop & 64.77 & $-1.56$ \\
    \quad w/o State & 63.40 & $-2.93$ \\
    \quad w/o Temporal & 64.84 & $-1.49$ \\
    \quad w/o Reflection & 58.66 & $-7.67$ \\
    \bottomrule
  \end{tabular*}
\end{table}

We conduct finer-grained module ablations on BEAM-1M, using an independent run of the full LGMem system as the reference. As shown in Table~\ref{tab:beam-module-ablations}, removing NER, TextRank, or multi-hop expansion reduces the Judge score, with the largest drop among the graph variants coming from removing TextRank (3.03 points). Removing explicit state and temporal processing lowers the score by 2.93 and 1.49 points, respectively. Removing reflection causes the largest drop overall (7.67 points), highlighting the value of using evidence gaps to guide follow-up retrieval over long histories.

\section{Prompts}
\label{app:prompts}

Angle brackets denote runtime placeholders; bracketed IF/ELSE markers indicate conditional branches and are not included in the model input.

\subsection{Shared Stateful Reflection}

\refstepcounter{lgmprompt}\label{prm:shared-reflection}
\begin{lgmpromptbox}{Prompt \thelgmprompt: Stateful reflection}
SYSTEM
You are a strict JSON assistant for retrieval planning. Return only one valid JSON object.

USER
We are improving retrieval for a memory QA system.
Your job is NOT to answer using outside knowledge. Inspect only the retrieved evidence.

Original question:
<ORIGINAL QUESTION>

[IF A QUESTION DATE IS AVAILABLE]
Question date / current date: <NORMALIZED DATE>
Use this date as question-time context when relevant.
[ELSE]
Question date / current date: unavailable.

Previous retrieval state:
<PREVIOUS STATE OR empty>

Previous retrieval queries:
<JSON LIST OF PREVIOUS QUERIES>

Current retrieved evidence:
<NUMBERED EVIDENCE BLOCKS>

Decide whether the current evidence is sufficient to answer the original question. Update the retrieval state: summarize known facts, propose a draft answer if possible, and identify exactly what information is still missing.

Be conservative when removing context: weak clues should be marked as possibly relevant, not irrelevant. Mark evidence as irrelevant only when it is clearly topic-only, generic advice, or not useful for answering the exact question.

If evidence is insufficient, generate retrieval subqueries that can find missing memory facts. Subqueries should be search phrases for evidence retrieval, not final answers. Preserve concrete constraints from the original question, such as entities, object types, actions, dates, people, locations, and preference words. Avoid generic subqueries that drop the topic or only ask for the answer type.

For count/list questions, split by counted actions or object types and include useful synonyms from the question. known_facts should list atomic candidate items/events/people and their evidence indices.

[IF THE QUESTION INVOLVES TIME, ORDER, COUNTS, LISTS, OR TOTALS]
For questions involving time, order, counts, lists, or totals, also populate structured_facts with atomic events/items/values. Use dates when available or inferable from evidence timestamps; leave date empty when no date is available.

OUTPUT FORMAT -- return JSON with exactly these keys:
@@MONO@@{
  "can_answer": true or false,
  "confidence": number between 0 and 1,
  "draft_answer": "current best short answer, or empty string",
  "known_facts": [
    {"fact": "...", "evidence_indices": [1],
     "answer_relevance": "direct|possible|background"}
  ],
  "structured_facts": [
    {"date": "YYYY-MM-DD or empty", "event_or_item": "...",
     "value": "...", "evidence_indices": [1],
     "relevance": "direct|possible|background"}
  ],
  "missing_information": ["..."],
  "subqueries": ["..."],
  "directly_relevant_evidence_indices": [1, 2],
  "possibly_relevant_evidence_indices": [3],
  "irrelevant_evidence_indices": [4],
  "irrelevant_evidence_confidence": {"4": 0.95},
  "rationale": "one short sentence"
}@@ENDMONO@@

At most <Kq> subqueries. Do not repeat previous retrieval queries.
\end{lgmpromptbox}
\color{black}

\subsection{Evidence Filtering}

\refstepcounter{lgmprompt}\label{prm:evidence-filter}
\begin{lgmpromptbox}{Prompt \thelgmprompt: Evidence filtering}
SYSTEM
You are a strict JSON assistant for retrieval planning. Return only one valid JSON object.

USER
Filter retrieved memory evidence for final QA.
Be conservative: keep weak but potentially useful clues. Never remove evidence that may contain a count item, preference, date, place, or user-stated fact relevant to the question.

Original question:
<ORIGINAL QUESTION>

Protected evidence indices that should be kept unless clearly impossible:
<JSON LIST OF PROTECTED INDICES>

Evidence:
<NUMBERED EVIDENCE BLOCKS>

OUTPUT FORMAT -- return JSON:
@@MONO@@{
  "keep_evidence_indices": [1, 2, 3],
  "remove_evidence_indices": [4],
  "rationale": "one short sentence"
}@@ENDMONO@@

Keep at most <FILTER TARGET K> evidence items unless more are clearly necessary.
\end{lgmpromptbox}
\color{black}

\subsection{Answer Generation}

\medskip
\noindent\textbf{LongMemEval-S.}\par
\vspace{4pt}
\refstepcounter{lgmprompt}\label{prm:lme-answer}
\begin{lgmpromptbox}{Prompt \thelgmprompt: LongMemEval-S unified answer prompt}
SYSTEM
You are a diligent memory question-answering agent. Use only the retrieved conversation evidence. Gather and verify all relevant information silently, then output only the final short answer.

USER
You need to answer a question from retrieved memory evidence. Write a short answer with exact words from the event whenever possible.

[IF A QUESTION DATE IS AVAILABLE]
# QUESTION CONTEXT
Question date / current date: <NORMALIZED QUESTION DATE>
Use this date as question-time context when relevant.

# RETRIEVED EVIDENCE
<NUMBERED RETRIEVED EVIDENCE; MAY INCLUDE A MARKED DERIVED-STATE BLOCK>

# QUESTION
<ORIGINAL QUESTION>

Rules:
- For yes/no or binary questions, output 'Yes', 'No', 'Likely yes', or 'Likely no'.
- For where/location/place questions, output a concrete and specific place name. If no exact name is mentioned, describe it briefly.
- For what/which questions, output one specific concrete item, event, subject, person, organization, place, or titled work directly asked for.
- For how many questions, output the number of tasks, objects, people, or events asked for; do not output the number of broad physical categories.
- For other questions, output only the minimal answer: a key phrase, entity, value, date, amount, or concise list.
- There may be multiple answers; synthesize all relevant retrieved evidence before answering.
- Write the answer with exact words or values from the evidence whenever possible.
- Do not include reasoning, explanations, citations, evidence IDs, or JSON.
- If the retrieved evidence is insufficient, answer exactly: Insufficient context.

[IF THE QUESTION IS TEMPORAL]
- For temporal questions, use absolute dates in the evidence and timestamp metadata to compute the requested time difference.
- For elapsed-time questions, compare the relevant event dates and answer in the unit requested by the question.
- For current/latest/most recent questions, choose the newest directly relevant event or value.

Final answer:
\end{lgmpromptbox}
\color{black}

\medskip
\noindent\textbf{BEAM.}\par
\vspace{4pt}
\refstepcounter{lgmprompt}\label{prm:beam-answer}
\begin{lgmpromptbox}{Prompt \thelgmprompt: BEAM unified answer prompt}
SYSTEM
You are a memory question-answering assistant. Use only retrieved conversation evidence and timestamp metadata. Adapt the final answer form to the question, reason silently, and output only the answer.

USER
Answer this memory QA item using the retrieved conversation evidence. The context may contain raw turns, supporting evidence, and a retrieval-state summary.

[IF A QUESTION DATE IS AVAILABLE]
# QUESTION CONTEXT
Question date / current date: <NORMALIZED QUESTION DATE>
Use this date as question-time context when relevant.

# RETRIEVED EVIDENCE
<NUMBERED RETRIEVED EVIDENCE; MAY INCLUDE A MARKED DERIVED-STATE BLOCK>

# QUESTION
<ORIGINAL QUESTION>

# RULES
- Use only the retrieved evidence and timestamp metadata; do not use outside knowledge.
- Infer the required answer form from the question wording. Do not assume access to a category label.
- Return one final answer only. Do not include reasoning, citations, evidence IDs, or JSON.
- Be concise, but include all fields needed to make the answer complete.
- If the retrieved evidence is insufficient, explicitly state which requested information is missing.
- For contradiction or conflict questions, explicitly state that the memories conflict, mention both conflicting statements, and say that confirmation is needed.
- For unavailable-information questions, distinguish supported facts from missing details without making unsupported inferences.
- For event-ordering questions, output the requested ordered events/items in order and preserve exact names and date clues when available.
- For information-extraction questions, output the exact value, name, date, item, or text span requested by the question.
- For knowledge-update or latest/current questions, compare old and updated values and answer with the latest directly supported value unless the question asks for the old value.
- For count, list, or multi-session questions, aggregate distinct matching facts across all evidence; include the count and a compact list of item names when that prevents ambiguity.
- For preference questions, answer with the supported preference or constraint profile, including likes, dislikes, avoid/heavy/lightweight constraints, and accepted options when relevant.
- For instruction-following questions, preserve the user-requested format, tool, style, or constraint exactly when evidence states it.
- For summarization questions, cover every requested dimension with a compact but complete answer; do not collapse multi-part summaries into a single vague phrase.
- For temporal questions, identify the relevant start and end events, use evidence dates or resolved timestamps, and answer in the requested unit.

[IF THE QUESTION IS TEMPORAL]
- Use absolute dates written in the evidence as event dates.
- Use conversation timestamps only to resolve relative dates or recency when the event text itself is relative.
- For elapsed-time questions, compute the elapsed time between the exact events named in the question and include endpoints if useful.

Final answer:
\end{lgmpromptbox}
\color{black}

\end{document}

%% file: math_commands.tex
\usepackage{amsmath,amsfonts,bm}

\def\eqref#1{equation~\ref{#1}}

\def\1{\bm{1}}

\DeclareMathAlphabet{\mathsfit}{\encodingdefault}{\sfdefault}{m}{sl}
\SetMathAlphabet{\mathsfit}{bold}{\encodingdefault}{\sfdefault}{bx}{n}



%% file: iclr2027_conference.bib
@article{zhang2025memorysurvey,
  title = {A Survey on the Memory Mechanism of Large Language Model-based Agents},
  author = {Zhang, Zeyu and Dai, Quanyu and Bo, Xiaohe and Ma, Chen and Li, Rui and Chen, Xu and Zhu, Jieming and Dong, Zhenhua and Wen, Ji-Rong},
  journal = {ACM Transactions on Information Systems},
  volume = {43},
  number = {6},
  pages = {1--47},
  year = {2025},
  doi = {10.1145/3748302},
  url = {https://doi.org/10.1145/3748302}
}

@article{du2025rethinkingmemory,
  title = {Rethinking Memory in {LLM} based Agents: Representations, Operations, and Emerging Topics},
  author = {Du, Yiming and Huang, Wenyu and Zheng, Danna and Wang, Zhaowei and Montella, Sebastien and Lapata, Mirella and Wong, Kam-Fai and Pan, Jeff Z.},
  journal = {arXiv preprint arXiv:2505.00675},
  year = {2025},
  doi = {10.48550/arXiv.2505.00675},
  url = {https://arxiv.org/abs/2505.00675}
}

@inproceedings{wu2025longmemeval,
  title = {{LongMemEval}: Benchmarking Chat Assistants on Long-Term Interactive Memory},
  author = {Wu, Di and Wang, Hongwei and Yu, Wenhao and Zhang, Yuwei and Chang, Kai-Wei and Yu, Dong},
  booktitle = {International Conference on Learning Representations},
  pages = {86809--86836},
  year = {2025},
  url = {https://proceedings.iclr.cc/paper_files/paper/2025/hash/d813d324dbf0598bbdc9c8e79740ed01-Abstract-Conference.html}
}

@inproceedings{maharana2024evaluating,
  title = {Evaluating Very Long-Term Conversational Memory of {LLM} Agents},
  author = {Maharana, Adyasha and Lee, Dong-Ho and Tulyakov, Sergey and Bansal, Mohit and Barbieri, Francesco and Fang, Yuwei},
  booktitle = {Proceedings of the 62nd Annual Meeting of the Association for Computational Linguistics (Volume 1: Long Papers)},
  pages = {13851--13870},
  year = {2024},
  doi = {10.18653/v1/2024.acl-long.747}
}

@inproceedings{tavakoli2026beam,
  title = {Beyond a Million Tokens: Benchmarking and Enhancing Long-Term Memory in {LLM}s},
  author = {Tavakoli, Mohammad and Salemi, Alireza and Ye, Carrie and Abdalla, Mohamed and Zamani, Hamed and Mitchell, J. Ross},
  booktitle = {International Conference on Learning Representations},
  pages = {133343--133429},
  year = {2026},
  url = {https://proceedings.iclr.cc/paper_files/paper/2026/hash/d7f0cfa0fe759b033d5262e1bb7d4065-Abstract-Conference.html}
}

@article{packer2023memgpt,
  title = {{MemGPT}: Towards {LLM}s as Operating Systems},
  author = {Packer, Charles and Wooders, Sarah and Lin, Kevin and Fang, Vivian and Patil, Shishir G. and Stoica, Ion and Gonzalez, Joseph E.},
  journal = {arXiv preprint arXiv:2310.08560},
  year = {2023},
  url = {https://arxiv.org/abs/2310.08560}
}

@article{zhong2024memorybank,
  title = {{MemoryBank}: Enhancing Large Language Models with Long-Term Memory},
  author = {Zhong, Wanjun and Guo, Lianghong and Gao, Qiqi and Ye, He and Wang, Yanlin},
  journal = {Proceedings of the AAAI Conference on Artificial Intelligence},
  volume = {38},
  number = {17},
  pages = {19724--19731},
  year = {2024},
  doi = {10.1609/aaai.v38i17.29946}
}

@inproceedings{chhikara2025mem0,
  title = {{Mem0}: Building Production-Ready {AI} Agents with Scalable Long-Term Memory},
  author = {Chhikara, Prateek and Khant, Dev and Aryan, Saket and Singh, Taranjeet and Yadav, Deshraj},
  booktitle = {ECAI 2025},
  pages = {2993--3000},
  publisher = {IOS Press},
  year = {2025},
  doi = {10.3233/FAIA251160},
  url = {https://doi.org/10.3233/FAIA251160}
}

@inproceedings{fang2026lightmem,
  title = {{LightMem}: Lightweight and Efficient Memory-Augmented Generation},
  author = {Fang, Jizhan and Deng, Xinle and Xu, Haoming and Jiang, Ziyan and Tang, Yuqi and Xu, Ziwen and Deng, Shumin and Yao, Yunzhi and Wang, Mengru and Qiao, Shuofei and Chen, Huajun and Zhang, Ningyu},
  booktitle = {International Conference on Learning Representations},
  pages = {98706--98729},
  year = {2026},
  url = {https://proceedings.iclr.cc/paper_files/paper/2026/hash/a05b72653ec5b473732129829ae04195-Abstract-Conference.html}
}

@inproceedings{xu2026memgas,
  title = {From Single to Multi-Granularity: Toward Long-Term Memory Association and Selection of Conversational Agents},
  author = {Xu, Derong and Wen, Yi and Jia, Pengyue and Zhang, Yingyi and Zhang, Wenlin and Wang, Yichao and Guo, Huifeng and Tang, Ruiming and Zhao, Xiangyu and Chen, Enhong and Xu, Tong},
  booktitle = {International Conference on Learning Representations},
  pages = {91581--91617},
  year = {2026},
  url = {https://proceedings.iclr.cc/paper_files/paper/2026/hash/93e444b4a1a64815631c3c74977ee200-Abstract-Conference.html}
}

@inproceedings{jiang2026magma,
  title = {{MAGMA}: A Multi-Graph based Agentic Memory Architecture for {AI} Agents},
  author = {Jiang, Dongming and Li, Yi and Li, Guanpeng and Li, Bingzhe},
  booktitle = {Proceedings of the 64th Annual Meeting of the Association for Computational Linguistics (Volume 1: Long Papers)},
  pages = {36848--36865},
  year = {2026},
  doi = {10.18653/v1/2026.acl-long.1709}
}

@inproceedings{ji2026mragent,
  title = {Memory is Reconstructed, Not Retrieved: Graph Memory for {LLM} Agents},
  author = {Ji, Shuo and Li, Yibo and Hooi, Bryan},
  booktitle = {Proceedings of the 43rd International Conference on Machine Learning},
  series = {Proceedings of Machine Learning Research},
  volume = {306},
  year = {2026},
  url = {https://icml.cc/virtual/2026/poster/60697}
}

@inproceedings{zhuang2026linearrag,
  title = {{LinearRAG}: Linear Graph Retrieval Augmented Generation on Large-Scale Corpora},
  author = {Zhuang, Luyao and Chen, Shengyuan and Xiao, Yilin and Zhou, Huachi and Zhang, Yujing and Chen, Hao and Zhang, Qinggang and Huang, Xiao},
  booktitle = {International Conference on Learning Representations},
  pages = {147053--147075},
  year = {2026},
  url = {https://proceedings.iclr.cc/paper_files/paper/2026/hash/ee1955739b91db042e659b6f782a5e79-Abstract-Conference.html}
}

@inproceedings{xu2025amem,
  title = {{A-Mem}: Agentic Memory for {LLM} Agents},
  author = {Xu, Wujiang and Liang, Zujie and Mei, Kai and Gao, Hang and Tan, Juntao and Zhang, Yongfeng},
  booktitle = {Advances in Neural Information Processing Systems},
  volume = {38},
  pages = {17577--17604},
  year = {2025},
  doi = {10.52202/085713-0593}
}

@inproceedings{shu2026remem,
  title = {{REMem}: Reasoning with Episodic Memory in Language Agent},
  author = {Shu, Yiheng and Jonnalagadda, Saisri Padmaja and Gao, Xiang and Guti{\'e}rrez, Bernal Jim{\'e}nez and Qi, Weijian and Das, Kamalika and Sun, Huan and Su, Yu},
  booktitle = {International Conference on Learning Representations},
  pages = {55958--55987},
  year = {2026},
  url = {https://proceedings.iclr.cc/paper_files/paper/2026/hash/5b93eda3b396a7f665a26fbf53655adc-Abstract-Conference.html}
}

@inproceedings{liu2026simplemem,
  title = {{SimpleMem}: Efficient Lifelong Memory for {LLM} Agents},
  author = {Liu, Jiaqi and Su, Yaofeng and Xia, Peng and Han, Siwei and Zheng, Zeyu and Xie, Cihang and Ding, Mingyu and Yao, Huaxiu},
  booktitle = {Proceedings of the 43rd International Conference on Machine Learning},
  series = {Proceedings of Machine Learning Research},
  volume = {306},
  year = {2026},
  url = {https://icml.cc/virtual/2026/poster/61640}
}

@inproceedings{pan2025secom,
  title = {{SeCom}: On Memory Construction and Retrieval for Personalized Conversational Agents},
  author = {Pan, Zhuoshi and Wu, Qianhui and Jiang, Huiqiang and Luo, Xufang and Cheng, Hao and Li, Dongsheng and Yang, Yuqing and Lin, Chin-Yew and Zhao, H. Vicky and Qiu, Lili and Gao, Jianfeng},
  booktitle = {International Conference on Learning Representations},
  pages = {91851--91885},
  year = {2025},
  url = {https://proceedings.iclr.cc/paper_files/paper/2025/hash/e56f394bbd4f0ec81393d767caa5a31b-Abstract-Conference.html}
}

@inproceedings{banerjee2026apexmem,
  title = {{APEX-MEM}: Agentic Semi-Structured Memory with Temporal Reasoning for Long-Term Conversational {AI}},
  author = {Banerjee, Pratyay and Moshtaghi, Masud and Subramanian, Shivashankar and Misra, Amita and Chadha, Ankit},
  booktitle = {Proceedings of the 64th Annual Meeting of the Association for Computational Linguistics (Volume 1: Long Papers)},
  pages = {16470--16489},
  year = {2026},
  doi = {10.18653/v1/2026.acl-long.749}
}

@inproceedings{xu2026structmem,
  title = {{StructMem}: Structured Memory for Long-Horizon Behavior in {LLM}s},
  author = {Xu, Buqiang and Chen, Yijun and Fang, Jizhan and Zhong, Ruobin and Yao, Yunzhi and Zhu, Yuqi and Du, Lun and Deng, Shumin},
  booktitle = {Proceedings of the 64th Annual Meeting of the Association for Computational Linguistics (Volume 2: Short Papers)},
  pages = {122--146},
  year = {2026},
  doi = {10.18653/v1/2026.acl-short.12}
}

@inproceedings{park2023generative,
  title = {Generative Agents: Interactive Simulacra of Human Behavior},
  author = {Park, Joon Sung and O'Brien, Joseph and Cai, Carrie Jun and Morris, Meredith Ringel and Liang, Percy and Bernstein, Michael S.},
  booktitle = {Proceedings of the 36th Annual ACM Symposium on User Interface Software and Technology},
  pages = {1--22},
  year = {2023},
  doi = {10.1145/3586183.3606763}
}

@article{rasmussen2025zep,
  title = {{Zep}: A Temporal Knowledge Graph Architecture for Agent Memory},
  author = {Rasmussen, Preston and Paliychuk, Pavlo and Beauvais, Travis and Ryan, Jack and Chalef, Daniel},
  journal = {arXiv preprint arXiv:2501.13956},
  year = {2025},
  url = {https://arxiv.org/abs/2501.13956}
}

@inproceedings{zhou2026mem1,
  title = {{MEM1}: Learning to Synergize Memory and Reasoning for Efficient Long-Horizon Agents},
  author = {Zhou, Zijian and Qu, Ao and Wu, Zhaoxuan and Kim, Sunghwan and Prakash, Alok and Rus, Daniela and Low, Bryan Kian Hsiang and Liang, Paul},
  booktitle = {International Conference on Learning Representations},
  pages = {58413--58438},
  year = {2026},
  url = {https://proceedings.iclr.cc/paper_files/paper/2026/hash/5fc8b3bdfbb9167b5144df5d3fae4616-Abstract-Conference.html}
}

@inproceedings{tang2026mnemis,
  title = {Mnemis: Dual-Route Retrieval on Hierarchical Graphs for Long-Term {LLM} Memory},
  author = {Tang, Zihao and Yu, Xin and Xiao, Ziyu and Wen, Zengxuan and Li, Zelin and Zhou, Jiaxi and Wang, Hualei and Wang, Haohua and Huang, Haizhen and Deng, Weiwei and Sun, Feng and Zhang, Qi},
  booktitle = {Proceedings of the 64th Annual Meeting of the Association for Computational Linguistics (Volume 1: Long Papers)},
  pages = {23914--23928},
  year = {2026},
  doi = {10.18653/v1/2026.acl-long.1096}
}

@inproceedings{yue2026hypermem,
  title = {{HyperMem}: Hypergraph Memory for Long-Term Conversations},
  author = {Yue, Juwei and Hu, Chuanrui and Sheng, Jiawei and Zhou, Zuyi and Zhang, Wenyuan and Liu, Tingwen and Guo, Li and Deng, Yafeng},
  booktitle = {Proceedings of the 64th Annual Meeting of the Association for Computational Linguistics (Volume 1: Long Papers)},
  pages = {35237--35254},
  year = {2026},
  doi = {10.18653/v1/2026.acl-long.1627}
}

@inproceedings{kang2025memoryos,
  title = {Memory {OS} of {AI} Agent},
  author = {Kang, Jiazheng and Ji, Mingming and Zhao, Zhe and Bai, Ting},
  booktitle = {Proceedings of the 2025 Conference on Empirical Methods in Natural Language Processing},
  pages = {25961--25970},
  publisher = {Association for Computational Linguistics},
  year = {2025},
  doi = {10.18653/v1/2025.emnlp-main.1318},
  url = {https://aclanthology.org/2025.emnlp-main.1318/}
}

@article{li2025memos,
  title = {{MemOS}: A Memory {OS} for {AI} System},
  author = {Li, Zhiyu and Xi, Chenyang and Li, Chunyu and Chen, Ding and Chen, Boyu and Song, Shichao and Niu, Simin and Wang, Hanyu and Yang, Jiawei and Tang, Chen and Yu, Qingchen and Zhao, Jihao and Wang, Yezhaohui and Liu, Peng and Lin, Zehao and Wang, Pengyuan and Huo, Jiahao and Chen, Tianyi and Chen, Kai and Li, Kehang and Tao, Zhen and Lai, Huayi and Wu, Hao and Tang, Bo and Wang, Zhengren and Fan, Zhaoxin and Zhang, Ningyu and Zhang, Linfeng and Yan, Junchi and Yang, Mingchuan and Xu, Tong and Xu, Wei and Chen, Huajun and Wang, Haofen and Yang, Hongkang and Zhang, Wentao and Xu, Zhi-Qin John and Chen, Siheng and Xiong, Feiyu},
  journal = {arXiv preprint arXiv:2507.03724},
  year = {2025},
  url = {https://arxiv.org/abs/2507.03724}
}

@inproceedings{latimer2026hindsight,
  title = {Hindsight: Structured Agent Memory that Retains, Recalls, and Reflects},
  author = {Latimer, Christopher and Boschi, Nicol{\`o} and Neeser, Andrew and Bartholomew, Chris and Srivastava, Gaurav and Wang, Xuan and Ramakrishnan, Naren},
  booktitle = {Proceedings of the 64th Annual Meeting of the Association for Computational Linguistics (Volume 3: System Demonstrations)},
  pages = {275--285},
  year = {2026},
  doi = {10.18653/v1/2026.acl-demo.27}
}

@inproceedings{lewis2020rag,
  title = {Retrieval-Augmented Generation for Knowledge-Intensive {NLP} Tasks},
  author = {Lewis, Patrick and Perez, Ethan and Piktus, Aleksandra and Petroni, Fabio and Karpukhin, Vladimir and Goyal, Naman and K{\"u}ttler, Heinrich and Lewis, Mike and Yih, Wen-tau and Rockt{\"a}schel, Tim and Riedel, Sebastian and Kiela, Douwe},
  booktitle = {Advances in Neural Information Processing Systems},
  volume = {33},
  pages = {9459--9474},
  year = {2020},
  url = {https://proceedings.neurips.cc/paper/2020/hash/6b493230205f780e1bc26945df7481e5-Abstract.html}
}

@inproceedings{sarthi2024raptor,
  title = {{RAPTOR}: Recursive Abstractive Processing for Tree-Organized Retrieval},
  author = {Sarthi, Parth and Abdullah, Salman and Tuli, Aditi and Khanna, Shubh and Goldie, Anna and Manning, Christopher D.},
  booktitle = {International Conference on Learning Representations},
  pages = {32628--32649},
  year = {2024},
  url = {https://proceedings.iclr.cc/paper_files/paper/2024/hash/8a2acd174940dbca361a6398a4f9df91-Abstract-Conference.html}
}

@inproceedings{gutierrez2025hipporag2,
  title = {From {RAG} to Memory: Non-Parametric Continual Learning for Large Language Models},
  author = {Guti{\'e}rrez, Bernal Jim{\'e}nez and Shu, Yiheng and Qi, Weijian and Zhou, Sizhe and Su, Yu},
  booktitle = {Proceedings of the 42nd International Conference on Machine Learning},
  series = {Proceedings of Machine Learning Research},
  volume = {267},
  pages = {21497--21515},
  year = {2025},
  url = {https://proceedings.mlr.press/v267/gutierrez25a.html}
}

@article{liu2024lostmiddle,
  title = {Lost in the Middle: How Language Models Use Long Contexts},
  author = {Liu, Nelson F. and Lin, Kevin and Hewitt, John and Paranjape, Ashwin and Bevilacqua, Michele and Petroni, Fabio and Liang, Percy},
  journal = {Transactions of the Association for Computational Linguistics},
  volume = {12},
  pages = {157--173},
  year = {2024},
  doi = {10.1162/tacl_a_00638}
}

@inproceedings{trivedi2023ircot,
  title = {Interleaving Retrieval with Chain-of-Thought Reasoning for Knowledge-Intensive Multi-Step Questions},
  author = {Trivedi, Harsh and Balasubramanian, Niranjan and Khot, Tushar and Sabharwal, Ashish},
  booktitle = {Proceedings of the 61st Annual Meeting of the Association for Computational Linguistics (Volume 1: Long Papers)},
  pages = {10014--10037},
  year = {2023},
  doi = {10.18653/v1/2023.acl-long.557}
}

@inproceedings{asai2024selfrag,
  title = {{Self-RAG}: Learning to Retrieve, Generate, and Critique through Self-Reflection},
  author = {Asai, Akari and Wu, Zeqiu and Wang, Yizhong and Sil, Avi and Hajishirzi, Hannaneh},
  booktitle = {International Conference on Learning Representations},
  pages = {9112--9141},
  year = {2024},
  url = {https://proceedings.iclr.cc/paper_files/paper/2024/hash/25f7be9694d7b32d5cc670927b8091e1-Abstract-Conference.html}
}

@misc{honnibal2020spacy,
  title = {{spaCy}: Industrial-Strength Natural Language Processing in Python},
  author = {Honnibal, Matthew and Montani, Ines and Van Landeghem, Sofie and Boyd, Adriane},
  year = {2020},
  publisher = {Zenodo},
  doi = {10.5281/zenodo.1212303}
}

@inproceedings{mihalcea2004textrank,
  title = {{TextRank}: Bringing Order into Text},
  author = {Mihalcea, Rada and Tarau, Paul},
  booktitle = {Proceedings of the 2004 Conference on Empirical Methods in Natural Language Processing},
  pages = {404--411},
  year = {2004},
  url = {https://aclanthology.org/W04-3252/}
}

@inproceedings{reimers2019sentencebert,
  title = {Sentence-{BERT}: Sentence Embeddings using Siamese {BERT}-Networks},
  author = {Reimers, Nils and Gurevych, Iryna},
  booktitle = {Proceedings of the 2019 Conference on Empirical Methods in Natural Language Processing and the 9th International Joint Conference on Natural Language Processing},
  pages = {3982--3992},
  year = {2019},
  doi = {10.18653/v1/D19-1410}
}
